%% file: iclr2027_conference.tex
\documentclass{article} 
\usepackage{iclr2027_conference,times}

\input{math_commands.tex}

\usepackage{hyperref}
\usepackage{url}
\usepackage{graphicx} 
\usepackage{booktabs}
\usepackage[utf8]{inputenc}
\usepackage{amsmath, amssymb}
\usepackage{mathrsfs}
\usepackage{multirow,multicol}
\usepackage{tabularray}
\usepackage{graphicx}
\usepackage{algorithm}
\usepackage{algorithmic}
\usepackage{wrapfig}
\usepackage[table]{xcolor}
\usepackage{booktabs}      
\usepackage{siunitx}       
\usepackage{makecell} 
\usepackage{array} 
\usepackage{caption}

\title{
Grounding Visual Evidence for Long-Range Language-Conditioned Navigation
}

\author{Yufei Zhang\textsuperscript{1}, Zeyu Jiang\textsuperscript{1},
Kunpeng Tu\textsuperscript{1}, and Changhao Chen\textsuperscript{1,2}\thanks{Corresponding author.} \\
\textsuperscript{1}The Hong Kong University of Science and Technology (Guangzhou) \\
\textsuperscript{2}The Hong Kong University of Science and Technology \\
}

\iclrfinalcopy 
\begin{document}

\maketitle

\begin{abstract}
Long-range language-conditioned visual navigation (LCVN) requires embodied agents to follow natural-language instructions across environments spanning hundreds of meters. Topology-based LCVN relies on visual appearance for target retrieval, map construction, and navigation, but appearance becomes an unreliable proxy for task relevance at long range: similar landmarks confuse retrieval, visually redundant observations can be instruction-critical, and appearance variation causes waypoint errors to accumulate. We present \textbf{GRONav}, a unified grounded topology-based navigation framework that makes visual evidence decision-specific: retrieval is grounded in action and trajectory context, map compression in semantic composition, and navigation in geometric structure distilled from monocular depth. Experiments in CARLA and on a real quadrupedal robot demonstrate consistent gains in retrieval accuracy, navigation success, and robustness over strong baselines, while maintaining the lowest inference latency. GRONav achieves 91.7\% target retrieval accuracy, reduces topology size by 68.0\%, and improves real-world navigation performance by more than 25.0\% on 60--200m tasks.

\end{abstract}

\input{section/sec1_intro}

\input{section/sec2_relatework}
\input{section/sec3_method}

\input{section/sec4_exp}

\input{section/sec5_conclusion}

\subsection*{Acknowledgement}
This work was supported by the National Natural Science Foundation of China (NSFC) under Grant No. 62388101 and 62573370, the Key Area Project of the Education Department of Guangdong Province (No. 2025ZDZX3051), and the “Yangcheng Scholar” Research Project of the Guangzhou Municipal Education Bureau (No. 2026316142).

\subsection*{AI use statement}
In this work, we have not used generative AI tools for design or provide feedback on research  methodology or experiments, implement methods, assist with translation, clean and reformat dataset, support qualitative and thematic data analysis, interpret results. Generate synthetic data sets, help develop theoretical models or conceptual frameworks, formulate mathematical claims, provide critical ingredients for proving mathematical claims, assist in the writing of proofs, propose or refine hypotheses are not applicable to this work. Additionally, we used generative AI tools for edit a research paper to improve readability and propose a title or keywords for a research paper. We have reviewed all AI-assisted work. We take responsibility for the final content of this work, including text, claims or artifacts produced with the aid of generative AI.

\newpage
\bibliography{iclr2027_conference}
\bibliographystyle{iclr2027_conference}

\newpage
\appendix

\input{section/appendix}

\end{document}

%% file: math_commands.tex
\usepackage{amsmath,amsfonts,bm}

\def\eqref#1{equation~\ref{#1}}

\def\1{\bm{1}}

\DeclareMathAlphabet{\mathsfit}{\encodingdefault}{\sfdefault}{m}{sl}
\SetMathAlphabet{\mathsfit}{bold}{\encodingdefault}{\sfdefault}{bx}{n}



%% file: section/sec1_intro.tex
\section{Introduction}
\label{sec:intro}

Language-conditioned visual navigation (LCVN) requires embodied agents to understand natural-language instructions, ground them in visual observations, retrieve targets from a map, and execute image-goal-directed navigation in the physical world~\citep{zhang2024mg, dong2026language, jiang2025beyond, shah2023lm}. Unlike end-to-end vision-language navigation (VLN), which fuses language and vision within a single learned policy~\citep{zhang2024uni, dong2026language, zhang2025embodied}, 
LCVN explicitly relies on {visual appearance} as the common representation for language grounding, map construction, and navigation. This separation makes LCVN attractive for scalable and modular deployment, but also exposes a fundamental question: \emph{what visual evidence should be retained to serve as a reliable relevance signal at each stage of long-range navigation?}

\begin{figure*}[t]
  \centering
   \includegraphics[width=1\linewidth]{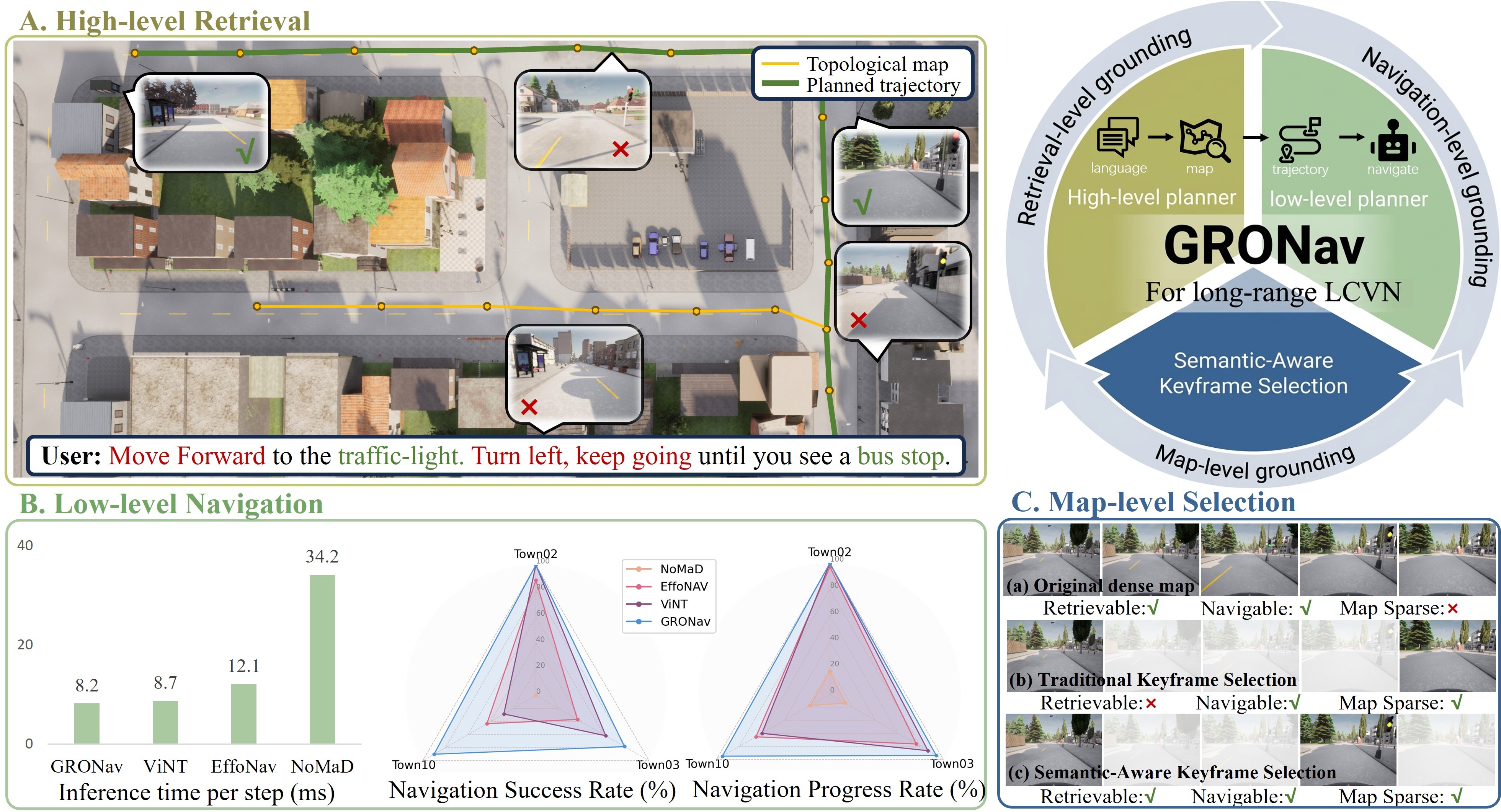}
   \caption{\small GRONav addresses long-range LCVN by grounding the task across three levels: (A) Action grounding disambiguates semantically similar targets by aligning instructions with candidate trajectories. (B) Spatially grounding navigation achieves higher success rates with lower inference latency than prior methods. (C) Semantic grounding guides keyframe selection to preserve nodes beneficial for both retrieval and navigation.}
   \label{fig0}
   \vspace{-10pt}
\end{figure*}

This question becomes critical as the navigation range grows, when agents must interpret free-form instructions and traverse environments spanning hundreds of meters, as required by service robots and autonomous delivery systems~\citep{chen2025astra}. At this scale, appearance alone is an unreliable proxy for task relevance, but \emph{why} it fails differs across the LCVN pipeline. During \textit{retrieval}, visually similar landmarks may occur at different locations, making isolated-view matching insufficient to identify the intended target (Figure~\ref{fig0}A). During \textit{mapping}, visually redundant observations may contain instruction-critical landmarks, making appearance-based compression discard information that matters for subsequent decisions (Figure~\ref{fig0}C). During \textit{navigation}, appearance variation can perturb waypoint prediction, and small local errors accumulate over long trajectories (Figure~\ref{fig0}B).


These failure modes are closely coupled through the navigation pipeline. Map construction determines which landmarks remain available for retrieval; consequently, discarding instruction-critical landmarks cannot be compensated for by more accurate visual matching. Retrieval, in turn, determines the subgoals that guide low-level navigation, meaning that incorrect target identification can misdirect an otherwise reliable controller. Meanwhile, appearance variations during navigation introduce waypoint errors that may accumulate over long trajectories. Such error propagation suggests that improving individual components in isolation is insufficient for reliable long-range navigation. This leads to our central principle: \emph{visual evidence should be selected and grounded according to the specific decision it supports, rather than treated as a universal similarity signal.}

Motivated by this principle, we propose \textbf{GRONav}, a unified \textbf{Gro}unded topology-based \textbf{Nav}igation framework that grounds visual evidence across the LCVN pipeline. GRONav introduces three complementary mechanisms. First, {action-grounded retrieval} decomposes instructions into semantic landmarks and action directives, and matches these directives against candidate trajectory signatures, allowing retrieval to distinguish visually similar targets using {trajectory-level} evidence rather than isolated views (Figure~\ref{fig0}A). Second, {semantically grounded map compression} introduces Semantic-Grounded Keyframe Selection (SKS), which jointly considers semantic composition and visual change to preserve instruction-critical landmarks while substantially reducing topology size (Figure~\ref{fig0}C). Third, {spatially grounded navigation} exposes spatial structure from visual observations through feature alignment and lightweight gated attention, enabling efficient waypoint prediction that is less sensitive to appearance variation (Figure~\ref{fig0}B).
Together, these components turn visual appearance from a generic matching signal into a \emph{decision-specific representation} shared across retrieval, mapping, and navigation. Unlike prior topology-based methods that focus on individual components~\citep{shah2023vint, sridhar2023nomad, mei2025urbannav, zeng2025navidiffusor}, GRONav evaluates the complete pipeline across both simulation and real-world deployment. Experiments in CARLA and on a real-world quadrupedal robot demonstrate consistent improvements in retrieval accuracy, navigation performance, and efficiency. GRONav achieves {91.7\% target retrieval accuracy} while reducing map size by {68.0\%}, and improves real-world navigation performance over all baselines by more than {25.0\%} on 70--200 m tasks.
Our contributions are summarized as follows:
\begin{itemize}  
    \item We identify the distinct yet interdependent requirements for visual evidence in long-range LCVN and propose GRONav, a unified topology-based navigation framework that grounds visual evidence according to the decision-specific retrieval, mapping, and navigation.
    \item We develop three complementary mechanisms: action-grounded retrieval that leverages trajectory context to disambiguate targets, semantic-grounded keyframe selection that preserves instruction-critical landmarks, and spatially grounded navigation that exploits geometric features for robust waypoint prediction.
    \item We conduct comprehensive evaluations in CARLA and in real-world quadrupedal robot deployments, demonstrating consistent improvements over strong baselines in target retrieval accuracy, topological map compression, navigation performance, and inference efficiency.
\end{itemize}

%% file: section/sec2_relatework.tex
\section{Related Work}
\label{sec:related}

\textbf{Topology-based language-conditioned visual navigation.} 
In contrast to end-to-end VLN policies that map language and observations directly to actions~\citep{zhang2024navid, zhang2024uni, cheng2025navila, zhang2025embodied, zhang2026sparse, internvla-n1}, topology-based LCVN keeps an explicit map and a separate retrieval step, which makes the pipeline easier to interpret and to deploy over long horizons~\citep{shah2026wildos, laina2025findanything, hirose2024lelan}. LM-Nav~\citep{shah2023lm} established this line by decomposing the instruction into an ordered list of landmarks with an LLM and matching each landmark to a graph node through CLIP similarity. Follow-up work explores generalization strategies at the levels of policy learning and graph construction~\citep{hirose2024lelan, duan2026causalnav}. 
Our work, by contrast, focuses on LCVN in long-scale tasks, where we find that visual appearance typically degrades along multiple perspectives; we therefore propose GRONav to address them systematically. We investigate this question by varying the visual evidence at each stage: trajectory-level action for retrieval, semantic composition for mapping, and geometric structure for navigation.

\textbf{Visual appearance in long-range navigation.} Prior work addresses the reliability of visual appearance at different stages of the pipeline.
For \emph{target retrieval}, LM-Nav~\citep{shah2023lm} matches each landmark to a graph node by CLIP similarity, and later systems extend retrieval with open-vocabulary mapping and object search~\citep{laina2025findanything, shah2026wildos}. These methods score nodes mainly by semantic similarity of individual views, which becomes ambiguous when similar landmarks appear at several locations.
For \emph{map construction}, topological graphs are usually built by subsampling the traversal at fixed intervals~\citep{shah2023vint, shah2023lm}, while keyframe selection in SLAM and 3D reconstruction relies on feature tracking or photometric and structural change~\citep{mur2015orb, mur2017orb, jha2025adaptive}. These criteria measure visual novelty rather than relevance to future instructions.
For \emph{low-level navigation}, image-goal policies improve generalization through large-scale training~\citep{shah2022gnm, shah2023vint}, diffusion-based action generation~\citep{sridhar2023nomad, ren2025prior, zeng2025navidiffusor}, foundation-model encoders~\citep{shen2025effonav}, or localization against reference trajectories~\citep{busch2026learning}, and \citet{guerrier2026vision} report that waypoint errors still accumulate over long real-world routes. In summary, each line of work mentioned above addresses one stage to some extent in isolation. GRONav instead treats the three stages jointly and grounds each in the signal its decision requires.

%% file: section/sec3_method.tex
\section{Method}
\label{sec:method}

\textbf{Framework Overview.} GRONav consists of three key modules, each grounding a distinct signal at a different level of the navigation stack.
The \emph{high-level planner} (Section~\ref{sec:retrieval}) interprets the instruction, decomposes it into semantic landmarks and action directives, and searches the topological graph to retrieve a sequence of subgoal nodes.
The \emph{low-level controller} (Section~\ref{sec:policy}) sequentially navigates the robot between subgoal nodes using a lightweight policy model that aligns visual representations with monocular depth cues.
Finally, \emph{semantic-grounded keyframe selection} (Section~\ref{sec:sks}) retains only visually distinctive or semantically informative frames, allowing the topological graph to remain compact while preserving nodes essential for retrieval and navigation.


\textbf{Problem formulation.}
We represent the environment as a graph $\mathcal{G}=(\mathcal{V},\mathcal{E})$, where each node $v\in\mathcal{V}$ stores an ego-centric RGB observation $\mathbf{o}_v$, and each edge $(u,v)\in\mathcal{E}$ indicates navigability between adjacent nodes.
Given a natural language instruction $\mathcal{I}$, the high-level planner predicts a goal-node trajectory  $\bar{\mathbf{v}} = (v_1, v_2, \dots, v_n)$ over $\mathcal{G}$. The low-level controller then sequentially guides the robot toward each subgoal node $v_i$, using its associated observation $\mathbf{o}_{v_i}$ as a visual target.


\subsection{Action-Grounded Target Retrieval for High-Level Planner}
\label{sec:retrieval}
Natural language instructions contain two complementary forms of information: semantic landmarks that specify \emph{what} to look for and action directives that indicate \emph{how} to reach them.
Most existing LCVN methods primarily focus on semantic grounding while placing limited emphasis on action information. In contrast, GRONav explicitly grounds action directives onto graph trajectories.

We employ Qwen3~\citep{qwen3} to parse the instruction $\mathcal{I}$ into two aligned sequences $\bar{\boldsymbol{\mathbf{d}} } $ and $\bar{\mathbf{a}}$ of length $n$:
\begin{equation*}
\bar{\boldsymbol{\mathbf{d}} } = (d_1,\dots,d_n), \qquad \bar{\mathbf{a}} = (a_1,\dots,a_n),
\end{equation*}
where $d_i$ denotes the $i$-th semantic landmark description and $a_i$ consists of $ \{\texttt{move forward},\,\texttt{turn left},\,\texttt{turn right},\,\texttt{stop}\}$ represents the action sequence preceding $d_i$. 
For instructions without explicit action directives, we set $a_i = \emptyset$.

For each candidate node $v \in \mathcal{V}$, we compute a grounded retrieval score that jointly incorporates semantic and action information.
The semantic score is computed as the CLIP~\citep{radford2021learning} cosine similarity between the node image $\mathbf{o}_v$ and the landmark description $d_i$.
The action score measures the consistency between the prescribed directive sequence $a_i$ and the physical trajectory from the current robot position to node $v$. To obtain trajectory signatures, we apply DPVO~\citep{teed2023deep} to image sequences along the graph path connecting the current node and candidate node $v$, producing a sequence of relative poses. Each inter-frame motion is classified according to its yaw variation using a fixed angular threshold, yielding a trajectory action sequence $\mathbf{s}(v)$. The retrieval score at phase $i$ is defined as:
\begin{equation}
R(v,\, d_i,\, a_i) =
  \text{CLIP}(\mathbf{o}_v,\, d_i)
  + \frac{\text{LCS}\bigl(\mathbf{s}(v),\, a_i\bigr)}
         {\max\!\bigl(|\mathbf{s}(v)|,\, |a_i|\bigr)},
\label{eq:reward}
\end{equation}
where $\text{LCS}(\cdot,\cdot)$ denotes the Longest Common Subsequence length, which quantifies alignment between observed heading changes and prescribed action directives.

We recover the goal-node trajectory $\bar{\mathbf{v}} = (v_1,\dots,v_n)$ via dynamic programming over $\mathcal{G}$.
At phase $i$, we evaluate all nodes $v$ reachable within a fixed radius and compute
\begin{equation}
Q^{(i)}(v) = \max_{u \in \mathcal{B}^{(i-1)}} \left[ Q^{(i-1)}(u) + R(v, d_i, a_i) - \alpha \cdot D(v, u) \right],
\label{eq:dp}
\end{equation}
where $D(v, u)$ denotes graph distance and penalizes spatially inconsistent transitions, and $\alpha$ controls the regularization strength. The beam $\mathcal{B}^{(i)}$ keeps the 5 nodes with the highest $Q^{(i)}$ as starting nodes for phase $i+1$. We initialize $\mathcal{B}^{(0)}$ as the robot's current node with $Q^{(0)} = 0$, and recover $\bar{\mathbf{v}}$ by backtracking from the highest-scoring node in $\mathcal{B}^{(n)}$. This formulation performs best-first search over a graph with instruction-conditioned edge weights~\citep{dijkstra2022note}, yielding an interpretable retrieval process that explicitly reveals the landmark and action evidence underlying each node selection.

\begin{figure*}[tp]
  \centering
   \includegraphics[width=1\linewidth]{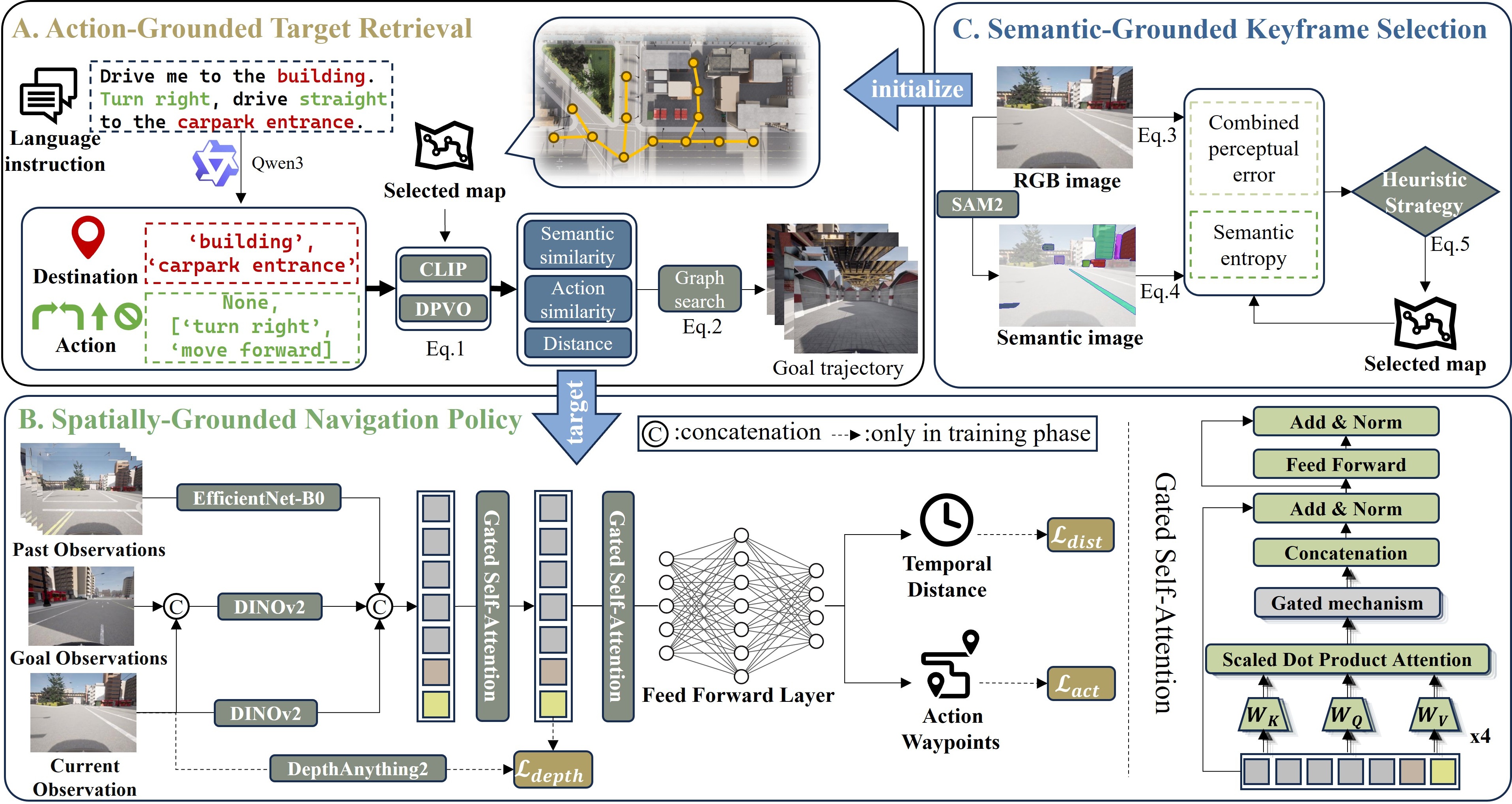}
   \caption{\small Overview of GRONav. \textbf{(A)} Action-grounded retrieval decomposes instructions into semantic and action components and performs graph-based trajectory search. \textbf{(B)} Semantic-grounded keyframe selection constructs a compact topological map by retaining frames with high visual change or semantic entropy. \textbf{(C)} The spatially grounded navigation policy sequentially executes navigation to retrieved goal nodes.
   }
   \label{fig1}
   \vspace{-5pt}
\end{figure*}

\subsection{Spatially-Grounded Navigation Policy for Low-Level Controller}
\label{sec:policy}


Following prior image-goal navigation approaches~\citep{shah2023vint,shen2025effonav,sridhar2023nomad}, the low-level controller in GRONav receives the current observation $\mathbf{o}_t$, a history of $T=5$ previous observations $\mathbf{o}_{t-T:t}$, and the retrieved goal image $\mathbf{o}_g$.
The policy predicts both a temporal distance estimate $\hat{d}$ and a waypoint trajectory
$\hat{\mathbf{w}} = (\mathbf{w}_t, \dots, \mathbf{w}_{t+4})$ for the next five steps, where each waypoint
$\mathbf{w}_i = (x_i, y_i, \cos\theta_i, \sin\theta_i)$ represents a predicted pose relative to the current robot frame.

We encode $\mathbf{o}_t$ and $\mathbf{o}_g$ using DINOv2~\citep{oquab2023dinov2}, leveraging its strong semantic and spatial representations~\citep{guerrier2026vision}, while the observation history $\mathbf{o}_{t-T:t}$ is encoded using EfficientNet~\citep{tan2019efficientnet} for computational efficiency.
The resulting token sequence is processed by a gated self-attention network followed by an MLP prediction head:
\begin{equation}
\hat{\mathbf{w}},\, \hat{d}
  = f_\theta\!\bigl(\text{Concat}(\mathbf{o}_{t-T:t},\; \mathbf{o}_t,\; \mathbf{o}_g)\bigr).
\label{eq:policy}
\end{equation}

Visual encoders trained with appearance-centric objectives often exhibit diffuse attention patterns, commonly referred to as \emph{attention sinks}, resulting in limited spatial discriminability~\citep{kang2025see}.
To improve geometric awareness, we introduce a spatial alignment objective that transfers geometric priors from a frozen depth estimator, DepthAnythingV2~\citep{depth_anything_v2}, to the navigation policy.

Let $\mathbf{f}_{\text{depth}} \in \mathbb{R}^{D}$ denote the pooled depth feature extracted from the current observation, and let $\mathbf{f}_c \in \mathbb{R}^{D}$ denote the corresponding intermediate visual feature from the transformer decoder.
We align their feature distributions by minimizing the KL divergence:
\begin{equation}
\mathcal{L}_{\text{depth}} =
  \mathbb{E}_{b}\!\left[
    \text{KL}\!\left(
      \text{softmax}\!\left(\mathbf{f}^{(b)}_{\text{depth}}\right)
      \;\Big\|\;
      \text{softmax}\!\left(\text{MLP}\!\left(\mathbf{f}^{(b)}_c\right)\right)
    \right)
  \right],
\label{eq:depth}
\end{equation}
where $b$ indexes samples within the training batch.

We further introduce a learned gating mechanism after each attention layer to suppress redundant attention heads~\citep{qiu2025gated}. Interestingly, when combined with spatial alignment, the mode achieves strong  performance using only two transformer layers.
Further analysis is provided in Section~\ref{sec:nav_exp}.

\textbf{Training objective.}
Following~\citet{shah2022gnm}, waypoint coordinates are normalized according to the maximum speed of each robotic platform.
The overall training objective is defined as:
\begin{equation}
\mathcal{L} =
  \mathcal{L}_{\text{dist}}
  + \lambda_1\,\mathcal{L}_{\text{act}}
  + \lambda_2\,\mathcal{L}_{\text{depth}},
\label{eq:loss}
\end{equation}
where $\mathcal{L}_{\text{dist}} = \text{MSE}(\hat{d},\, \tilde{d})$ and
$\mathcal{L}_{\text{act}} = \text{MSE}(\hat{\mathbf{w}},\, \tilde{\mathbf{w}})$
denote the temporal-distance prediction loss and waypoint regression loss, respectively.
$\tilde{d}$ and $\tilde{\mathbf{w}}$ represent the ground-truth temporal distance and waypoint trajectory, while $\lambda_1$ and $\lambda_2$ are balancing coefficients specified in Appendix~\ref{sec:lambda}.

\subsection{Semantic-Grounded Keyframe Selection for Map Compression}
\label{sec:sks}
Topological graph construction for long-range LCVN presents a fundamental trade-off:
graphs built from densely sampled observations become prohibitively large in terms of storage and retrieval cost, whereas aggressive subsampling or generic graph compression techniques often remove frames that are crucial for downstream node retrieval and navigation.
To address this issue, we propose \textit{Semantic-Grounded Keyframe Selection (SKS)}, an online strategy that grounds semantic richness into map compression by jointly considering visual variation and object-level semantic information.

\textbf{Visual-change criterion.}
Scene variation is quantified using a combined perceptual metric~\citep{jha2025adaptive}:
\begin{equation}
e_{\text{vis}}(\mathbf{I}_\text{c},\, \mathbf{I}_\text{l})
  = \beta\, e_{\text{photo}}(\mathbf{I}_\text{c},\, \mathbf{I}_\text{l})
  + (1-\beta)\, e_{\text{ssim}}(\mathbf{I}_\text{c},\, \mathbf{I}_\text{l}),
\label{eq:etotal}
\end{equation}
where $e_{\text{photo}}$ denotes the mean absolute pixel-intensity difference and
$e_{\text{ssim}} = 1 - \text{SSIM}(\mathbf{I}_\text{c}, \mathbf{I}_\text{l})$ measures structural dissimilarity~\citep{wang2004image}. $\mathbf{I}_\text{c}$ and $\mathbf{I}_\text{l}$ represent the current frame and the most recently retained keyframe, respectively, while $\beta$ balances the contribution of the two terms.
To account for scene-dependent variation, we employ an adaptive threshold based on the running mean $\mu_t$ and standard deviation $\sigma_t$ of $e_{\text{vis}}$ over a sliding window.
A frame is selected under this criterion if:
\[
e_{\text{vis}}
\geq
\mu_t+\theta_\Delta\sigma_t.
\]
This adaptive formulation improves robustness across diverse environments without requiring manual threshold tuning.

\textbf{Semantic-entropy criterion.}
Visual change alone is insufficient for LCVN, since successful navigation requires preserving frames that contain semantically informative landmarks for future retrieval.
We therefore evaluate each frame according to its semantic entropy, which measures the information content of object-level scene composition.
We employ SAM~2~\citep{ravi2024sam2} to obtain pixel-wise segmentation with $m$ detected non-overlapping segmented regions.
The semantic entropy is defined as:
\begin{equation}
H_{\text{sem}}(\mathbf{I}_\text{c})
  = -\frac{1}{m+1}\!\left[
    \sum_{j=1}^{m} p_j \log p_j
    + \Bigl(1 - \textstyle\sum_{j=1}^{m} p_j\Bigr)
      \log\Bigl(1 - \textstyle\sum_{j=1}^{m} p_j\Bigr)
  \right],
\label{eq:hsem}
\end{equation}
where $p_j$ denotes the proportion of pixels assigned to category $j$, and the second term accounts for background regions not associated with any object category.
A high semantic entropy value $H_{\text{sem}}$ indicates a scene containing diverse semantic content and object coverage, making it a strong candidate for a landmark node even under limited visual variation.

A frame $\mathbf{I}_\text{c}$ is retained as a keyframe if either criterion is satisfied:
\begin{equation}
\text{select}(\mathbf{I}_\text{c}) =
\begin{cases}
\text{True}, & e_{\text{vis}} \geq \mu_t + \theta_t\,\sigma_t, \\
\text{True}, & H_{\text{sem}}(\mathbf{I}_\text{c}) \geq \theta_s, \\
\text{False}, & \text{otherwise,}
\end{cases}
\label{eq:select}
\end{equation}
subject to minimum and maximum inter-keyframe spacing constraints that prevent degenerate graph structures.
SKS operates online during map construction with negligible computational overhead.
The thresholds $\theta_t$ and $\theta_s$ determine the trade-off between graph compression and information retention, and their sensitivity is analyzed in Appendix~\ref{sec:impl}.

%% file: section/sec4_exp.tex
\begin{figure}[tp]
  \centering
  \small
  \setlength{\abovecaptionskip}{2pt}
  \setlength{\belowcaptionskip}{2pt}

  \begin{minipage}{0.52\textwidth}
  \centering
  \captionof{table}{Target retrieval accuracy (\%) on dense topological maps across three scenes.}
  \label{tab:retrieve_dense}
  
  \begin{tabular}{lccc}
  \toprule
  \textbf{Method} & \textbf{CLIP} & \textbf{CLIP + Qwen3} & \textbf{GRONav} \\
  \midrule
  Town02 & 50.0 & 25.0 & \textbf{100.0} \\
  Town03 & 37.5 & 50.0 & \textbf{87.5} \\
  Town10 & 37.5 & 62.5 & \textbf{87.5} \\
  Average & 41.7 & 45.8 & \textbf{91.7} \\
  \bottomrule
  \end{tabular}
  \vspace{-10pt}
  \end{minipage}
  \hfill
  \begin{minipage}{0.47\textwidth}
  \centering
  \includegraphics[width=\textwidth]{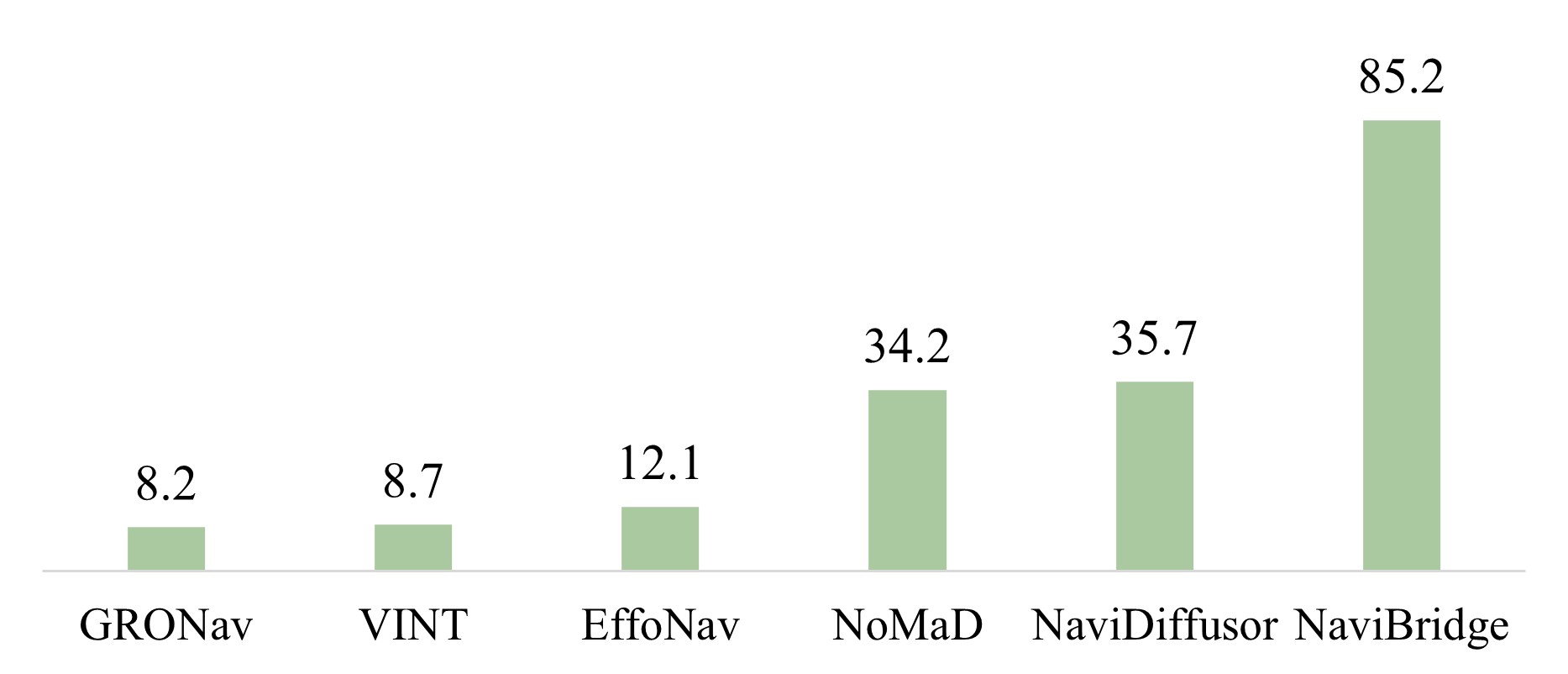}  
  \caption{Inference time per step (ms)}
  \label{fig:time}
  \end{minipage}
  \end{figure}

  \section{Experiments}
  \label{sec:exp}
  \vspace{-5pt}
  
\subsection{Experimental Setups}
\textbf{Model Training:} GRONav and all baselines are trained using four real-world navigation datasets -
RECON~\citep{shah2021rapid}, GoStanford~\citep{hirose2019deep},
SCAND~\citep{karnan2022socially}, and SACSoN~\citep{hirose2023sacson}.

\textbf{Simulation Experiments:} We first evaluate retrieval and navigation independently in the CARLA simulator~\citep{Dosovitskiy17}, and then assess the complete system in real-world environments. Task lists are shown in Appendix~\ref{sec:tasks}, we prioritize landmarks that appear multiple times in the topological graph as task destinations. 
We use three CARLA scenes with increasing complexity: Town02 (average trajectory length: 94.6~m), Town03 (111.3~m), and Town10 (174.4~m). Simulation experiments are conducted on an NVIDIA RTX5090. Following prior work~\citep{shah2023vint,wang2025dynanav}, we fine-tune GRONav and all baselines using 30 minutes of driving data collected in Town01 to alleviate failures caused by sharp turns.

\textbf{Real-world Deployment:} We additionally collect 30 minutes of onboard data to adapt the models to gait-induced camera motion from the quadruped platform. We then evaluate all methods in real-world scenarios. Real-world deployment runs on an NVIDIA RTX3080 laptop mounted onboard a Unitree GO2 quadruped equipped with an Intel RealSense D435i camera.

\textbf{Evaluation Metric:} We report Retrieval Accuracy (Acc) for goal retrieval, Success Rate (SR) and Progress Rate (PR) for navigation performance, and Compression Ratio (CR) for keyframe selection. 

\subsection{Target Retrieval Performance}
\label{sec:retrieval_exp}
We construct 24 tasks across the three CARLA scenes using densely sampled maps with node spacing of approximately 0.5~m.
The tasks range from simple single-target instructions (e.g., \textit{``Move forward to the gas station''}) to multi-step navigation commands with directional constraints (e.g., \textit{``Move forward then turn left at the museum, and go to the park with the sculpture''}).
We compare against two retrieval baselines.
The first, \textbf{CLIP-only}, selects the graph node with the highest image--text similarity score.
The second, \textbf{CLIP+Qwen3}, provides candidate node images together with the navigation instruction to Qwen3 and uses its confidence score for ranking.
Both methods rely solely on semantic information and do not explicitly model action directives.

Table~\ref{tab:retrieve_dense} reports retrieval accuracy across all scenes. GRONav achieves an average retrieval accuracy of 91.7\%, substantially outperforming other baselines.
The gains remain consistent across all environments, suggesting that grounding action directives onto candidate trajectories provides a strong disambiguation signal beyond semantic similarity alone. Interestingly, CLIP+Qwen3 occasionally performs worse than CLIP-only (e.g., Town02: 25.0\% vs.\ 50.0\%).
This observation suggests that naively using a language model as a retrieval confidence estimator may introduce additional errors when its interpretation of the instruction becomes inconsistent with the agent's visual context.

\begin{table}[t]
  \centering
  \small
  \setlength{\abovecaptionskip}{2pt}
  \setlength{\belowcaptionskip}{2pt}
  \caption{Navigation performance (\%) across CARLA scenes.}
  \setlength{\tabcolsep}{4pt}
  \renewcommand{\arraystretch}{1.15}
  \begin{tabular}{l c *{6}{cc}}
  \hline
  \textbf{Method} & Avg.
  & \multicolumn{2}{c}{ViNT}
  & \multicolumn{2}{c}{EffoNAV}
  & \multicolumn{2}{c}{NoMaD}
  & \multicolumn{2}{c}{NaviBridge}
  & \multicolumn{2}{c}{NaviDiffusor}
  & \multicolumn{2}{c}{\textbf{GRONav}} \\
  \cmidrule(lr){3-4}\cmidrule(lr){5-6}\cmidrule(lr){7-8}\cmidrule(lr){9-10}\cmidrule(lr){11-12}\cmidrule(lr){13-14}
  \textbf{Metric} & len (m) & SR & PR & SR & PR & SR & PR & SR & PR & SR & PR & SR & PR \\
  \hline
  Town02 & 94.6  & 100.0 & 100.0 & 88.3 & 97.1 & 0.0 & 17.2 & 0.0 & 19.8 & 0.0 & 22.3 & \textbf{100.0} & \textbf{100.0} \\
  Town03 & 111.3 & 61.7  & 86.4  & 36.7 & 76.2 & 0.0 & 13.6 & 0.0 & 13.0 & 0.0 & 13.6 & \textbf{78.3}  & \textbf{93.7}  \\
  Town10 & 174.4 & 28.3  & 59.9  & 43.3 & 65.2 & 0.0 & 17.5 & 0.0 & 29.2 & 0.0 & 18.1 & \textbf{90.0}  & \textbf{94.8}  \\
  Avg.   & 126.8 & 63.3  & 82.1  & 56.1 & 79.5 & 0.0 & 16.1 & 0.0 & 20.6 & 0.0 & 18.0 & \textbf{89.4}  & \textbf{96.2}  \\
  \hline
  \end{tabular}
  \label{tab:navigation_dense}
  \end{table}

\begin{figure}[tp]
  \centering
  \includegraphics[width=1\textwidth]{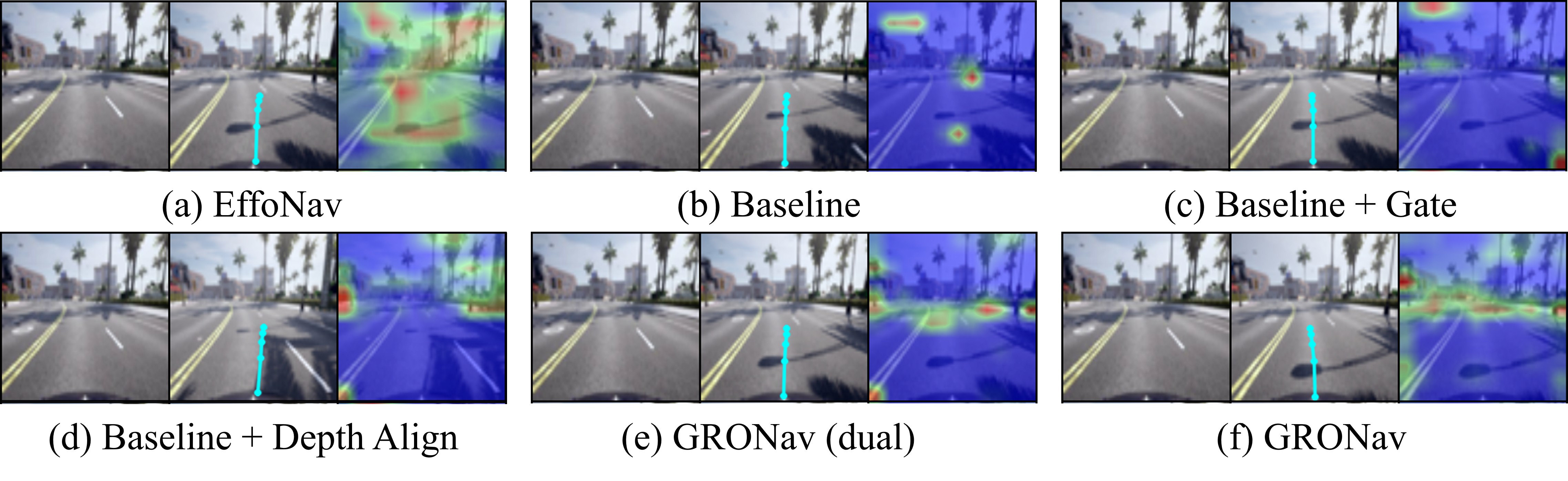}  
  \caption{Attention heatmaps for the navigation policy. Each column shows the target observation, the predicted waypoint trajectory, and the attention heatmap.}
  \label{fig2}

\end{figure} 

  
  

\subsection{Image-Goal Navigation Performance}
\label{sec:nav_exp}

We compare GRONav against two categories of image-goal navigation methods: (i) transformer-based approaches, including ViNT~\citep{shah2023vint} and EffoNAV~\citep{shen2025effonav}, and (ii) diffusion-based methods, including NoMaD~\citep{sridhar2023nomad}, NaviBridge~\citep{ren2025prior}, and NaviDiffusor~\citep{zeng2025navidiffusor}. Note that previous LCVN methods such as Lm-Nav~\citep{shah2023lm} and LeLaN~\citep{hirose2024lelan} using directly navigation methods belong to these two approaches (i.e., ViNT and NoMaD respectively).

We evaluate 12 long-range navigation tasks across Town02, Town03, and Town10, with trajectory lengths ranging from 50--300~m. Each task is repeated 15 times and averaged over trials. To isolate low-level control performance, all methods use the same goal nodes provided by GRONav’s high-level planner. The policy predicts a sequence of five waypoints in the robot frame, each represented as $(x_i, y_i, \cos\theta_i, \sin\theta_i)$; following standard practice~\citep{shen2025effonav,shah2023vint}, we execute the third waypoint and convert it into velocity commands, capped at 1.5~m/s and 0.8~rad/s.

Table~\ref{tab:navigation_dense} shows that GRONav achieves 89.4\% success rate and 96.2\% progress rate, outperforming the strongest baseline (ViNT) by 26.1\% percentage points in SR. Diffusion-based methods fail entirely on these long-range tasks, perform far worse than transformer-based methods. In fact, similar phenomena have been observed in many recent studies on end-to-end visual navigation~\citep{shen2025effonav, guerrier2026vision, zhou2026uninav}, here we attribute this to the following two perspectives. First, due to the longer distances, the velocity limit in our tasks are much higher than previous works (1.5 m/s and 0.8 rad/s vs. 0.2 m/s and 0.4 rad/s). This setting requires the model to correct itself promptly when it deviates, but the longer latency of diffusion methods hinders this process (Figure~\ref{fig:time}). Second, recent work on manipulation found that diffusion-based action heads perform well on specific tasks—perfectly learning multimodal action~\cite{chi2025diffusion}—while generalize worse than MLP- or transformer-based heads~\citep{ye2026starvla}. We believe this conclusion also applies to navigation tasks. Since we only finetune the model on a limited dataset, diffusion-based methods may quickly fit to the specific scenario bias while losing general navigation skills.


\begin{table}[tp]
  \centering
  \small
  \caption{Ablation study on navigation policy components.}
  \label{tab:navigation_dense_ablation}
  \setlength{\tabcolsep}{4pt}
  \renewcommand{\arraystretch}{1.15}
  \begin{tabular}{l c *{5}{cc}}
  \hline
  \textbf{Method} & Avg. & \multicolumn{2}{c}{Baseline} & \multicolumn{2}{c}{+ Gate} & \multicolumn{2}{c}{+ Spatial Align}  & \multicolumn{2}{c}{GRONav(dual)} & \multicolumn{2}{c}{GRONav} \\
  \cmidrule(lr){3-4}\cmidrule(lr){5-6}\cmidrule(lr){7-8}\cmidrule(lr){9-10}\cmidrule(lr){11-12}
  \textbf{Metric}& len (m) & SR & PR & SR & PR & SR & PR & SR & PR& SR & PR \\
  \hline
  Town02 & 94.6 & 63.3 & 77.2 & 66.7 & 81.1& 71.7 & 82.6 & 86.7 &92.4 &\textbf{100.0} & \textbf{100.0} \\
  Town03 & 111.3 & 0.0 & 29.3 & 42.5 & 49.7& 57.5 & 82.0 & 23.3& 57.9& \textbf{78.3} & \textbf{93.7} \\
  Town10 & 174.4 & 45.0 & 84.4 & 60.0 & 84.9& 53.3 & 75.9 &51.7& 73.9&  \textbf{90.0} & \textbf{94.8} \\
  Avg. & 126.8 & 36.1 & 63.6 & 56.4 & 71.9& 60.8 & 80.2 &53.9 &74.7 &\textbf{89.4} & \textbf{96.2} \\
  \hline
  \end{tabular}
\end{table}

\begin{figure}[tp]
  \centering
  \includegraphics[width=1\textwidth]{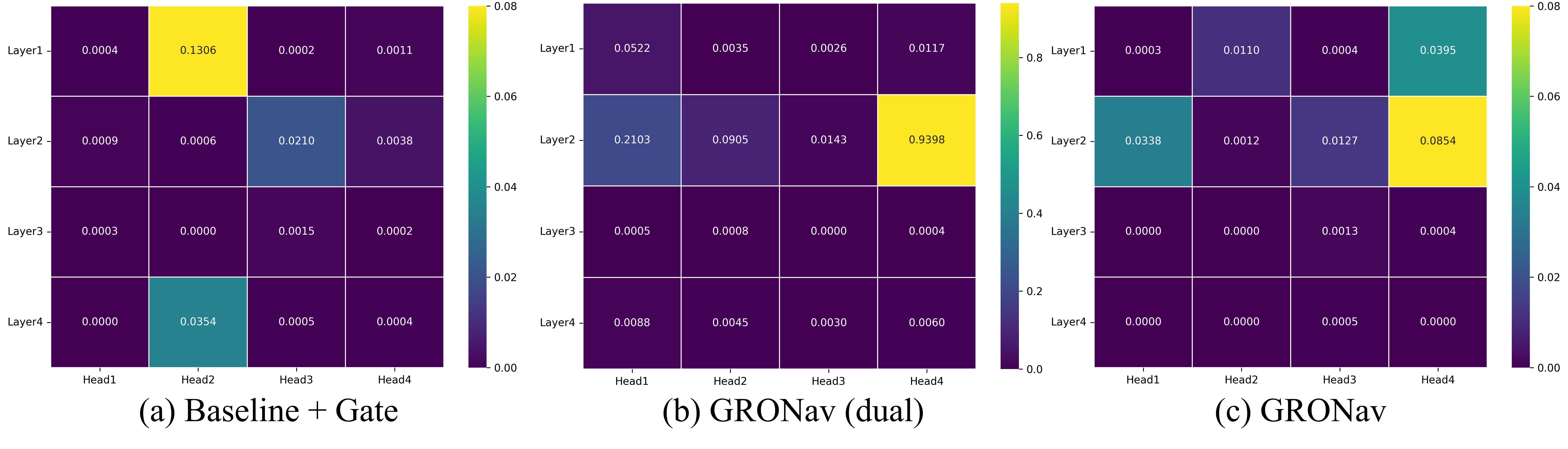} 
  \caption{Gate scores across the four attention layers of the navigation policy.}
  \label{gate}

\end{figure}

\subsection{Ablation Study on Navigation} 
\textbf{Component analysis.} Table~\ref{tab:navigation_dense_ablation} isolates the contribution of each component. Both the spatial alignment objective and gated attention improve performance, with complementary gains when combined. The main improvement comes from spatial alignment: as shown in Figure~\ref{fig2}, EffoNAV without alignment exhibits diffuse attention with weak spatial structure, whereas GRONav focuses on obstacles and navigable boundaries without explicit supervision. This suggests that depth alignment provides an implicit spatial grounding signal with improved interpretability.

Figure~\ref{fig2} further contrasts attention patterns. EffoNAV spreads attention broadly, offering little discriminative signal. GRONav without alignment over-concentrates on isolated salient points, producing spurious saliency. With alignment, GRONav selectively attends to obstacles, curbs, and passable boundaries—structures directly relevant to navigation—confirming that alignment induces task-relevant and interpretable attention without region-level labels.
The gating mechanism reduces model complexity. Prior methods~\citep{shah2023vint,shen2025effonav} typically use four-layer transformers, but with depth alignment, gate activations concentrate in the first two layers (Figure~\ref{gate}). Without alignment, gate patterns are less structured, suggesting that grounded geometry enables shallower, more efficient policies.

\textbf{Dual-Token Spatial Alignment.}
In Section~\ref{sec:policy}, spatial alignment is applied only to the current-frame token $o_t$. Here we evaluate GRONav(dual), which applies spatial alignment to both the current-frame token $o_t$ and the history tokens $o_{t-T:t}$. As shown in Table~\ref{tab:navigation_dense_ablation}, extending alignment to all input tokens yields only 53.9\% average SR, substantially worse than current-frame-only alignment (89.4\%). This issue relates to the gate score (as demonstrated in Figure~\ref{gate}) and shown as single-head collapse, where one gate value is significantly larger than the others. The reason is that aligning EfficientNet-encoded history tokens to depth features produced by a different encoder introduces new inconsistencies that the transformer cannot resolve, directly motivating GRONav's selective-alignment design.


\subsection{Topological Map Compression Evaluation}
  \label{sec:sks_exp}
  
 \begin{wrapfigure}{r}{0.6\textwidth} 
  \centering
  \scriptsize
  \captionof{table}{Retrieval Acc (\%) under different keyframe selection methods at matched compression rate (\%).}
  \label{tab:keyframe_retrieval}
  \begin{tabular}{lcccccccc}
  \toprule
  \textbf{Method} & \multicolumn{2}{c}{\textbf{AKS}} & \multicolumn{2}{c}{\textbf{ORB}} 
  & \multicolumn{2}{c}{\textbf{Uniform}} & \multicolumn{2}{c}{\textbf{SKS (ours)}} \\
  \cmidrule(lr){2-3}\cmidrule(lr){4-5}\cmidrule(lr){6-7}\cmidrule(lr){8-9}
  \textbf{Metric} & CR & Acc & CR & Acc & CR & Acc & CR & Acc \\
  \midrule
  Town02 & 69.6 & 62.5 &65.9 & 62.5 & 65.9 & \textbf{87.5} & 69.9 & \textbf{87.5} \\
  Town03 & 67.5 & 75.0 & 67.7 & 50.0 & 66.0 & 62.5 & 65.4 & \textbf{87.5} \\
  Town10 & 66.7 & \textbf{87.5} & 65.6 & 75.0 & 65.8 & 75.0 & 68.7 & 75.0 \\
  Avg. & 67.9 & 75.0 & 66.4 & 62.5 & 65.9 & 75.0 & 68.0 & \textbf{83.3} \\
  \bottomrule
  \end{tabular}
\end{wrapfigure}

\begin{table}[tp]
\centering
\scriptsize
\setlength{\abovecaptionskip}{2pt}
\setlength{\belowcaptionskip}{2pt}
\setlength{\tabcolsep}{3.5pt}   
\caption{Performance (SR, \%) on maps compressed by different keyframe selection methods.}
\label{tab:navigate_sparse}

\begin{tabular}{l *{12}{c}}
\toprule
\textbf{Scene} 
& \multicolumn{3}{c}{AKS} 
& \multicolumn{3}{c}{ORB} 
& \multicolumn{3}{c}{Uniform} 
& \multicolumn{3}{c}{\textbf{SKS (ours)}} \\
\cmidrule(lr){2-4}\cmidrule(lr){5-7}\cmidrule(lr){8-10}\cmidrule(lr){11-13}
& ViNT & EffoNAV & GRONav 
& ViNT & EffoNAV & GRONav 
& ViNT & EffoNAV & GRONav
& ViNT & EffoNAV & GRONav \\
\midrule
Town02 & 91.7 & 50.0 & 75.0 & 95.0 & 83.3 & 75.0 & 93.3 & 76.7 & 55.0 & 95.0 & 83.3 & 85.0 \\
Town03 & 65.0 & 46.7 & 73.3 & 68.3 & 33.3 & 77.7 & 60.0 & 40.0 & 73.3 & 58.3 & 50.0 & 81.7 \\
Town10 & 21.7 & 16.7 & 53.3 & 20.0 & 50.0 & 53.3 & 25.0 & 33.3 & 48.3 & 28.3 & 36.7 & 73.3 \\
Avg.   & 59.5 & 37.8 & 67.2 & 61.1 & 55.5 & 68.7 & 59.4 & 50.0 & 58.9 & 60.5 & 56.7 & 80.0 \\
\bottomrule
\end{tabular}
\end{table}

\begin{figure}[tp]
  \centering
  \includegraphics[width=1\textwidth]{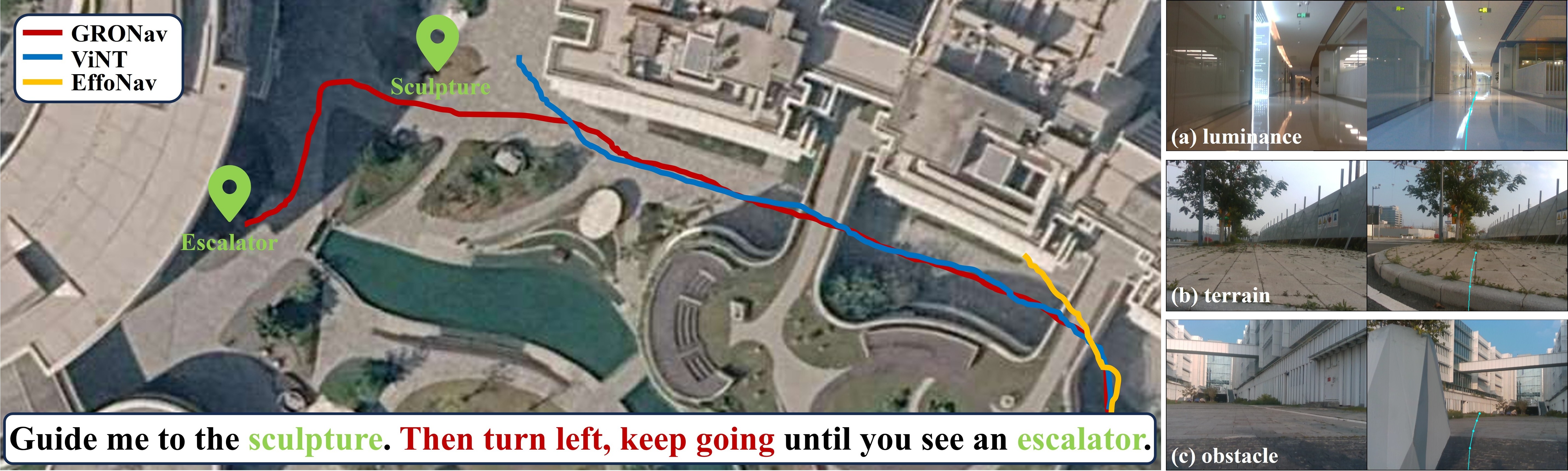}  
  \caption{Left: qualitative results of different methods in the real-world experiment. Right: challenges in real-world environment, each column shows the subgoal and the predicted waypoint.}
  \label{fig:illustrate}
\end{figure}

\textbf{Retrieval performance under map compression.}
To ensure a fair comparison, we compare SKS against three keyframe-selection baselines at a matched compression ratio of approximately 67\% (retaining $\sim$33\% of graph nodes): (i) uniform temporal sampling, (ii) ORB-based keyframe selection from ORB-SLAM~\citep{mur2015orb,mur2017orb}, and (iii) Adaptive Keyframe Selection (AKS)~\citep{jha2025adaptive}, which relies solely on visual variation.
Table~\ref{tab:keyframe_retrieval} shows that SKS achieves the highest average retrieval accuracy (83.3\%) while maintaining a comparable compression ratio. Relative to the dense-map setting in Table~\ref{tab:retrieve_dense}, only 2 of 24 targets are lost despite a 67\% reduction in map size. These results suggest that visual-change criteria alone are insufficient for LCVN and highlight the importance of semantic information for preserving retrieval-critical landmarks under aggressive map compression.

\textbf{Navigation performance under map compression.} Table~\ref{tab:navigate_sparse} evaluates navigation performance on compressed maps produced by different keyframe selection strategies across three navigation models. SKS achieves the highest SR in most of cases, indicating that it preserves nodes critical for both retrieval and downstream navigation. Compared with the dense setting in Table~\ref{tab:navigation_dense}, the degradation is also moderate in GRONav. Importantly, SKS is not coupled to GRONav: all evaluated models, including GRONav, ViNT, and EffoNAV.
This demonstrates that SKS is a general topology compression strategy that improves a wide range of navigation systems.

\subsection{Real-World Deployment on a Quadrupedal Robot}
  \label{sec:real}
\begin{wrapfigure}{r}{0.45\textwidth}  
  \centering
  \scriptsize
  \setlength{\tabcolsep}{4pt}
  \renewcommand{\arraystretch}{1.15}
  \captionof{table}{Navigation performance (\%) in real-world environment.}
  \label{tab:navigation_real}
  \begin{tabular}{l c *{3}{cc}}
  \hline
  \textbf{Method} & Avg.
  & \multicolumn{2}{c}{ViNT}
  & \multicolumn{2}{c}{EffoNAV}
  & \multicolumn{2}{c}{\textbf{GRONav}} \\
  \cmidrule(lr){3-4}\cmidrule(lr){5-6}\cmidrule(lr){7-8}
  \textbf{Metric} & len (m) & SR & PR & SR & PR & SR & PR \\
  \hline
  Indoor  & 98.2&33.3&61.5&5.6&33.9&\textbf{66.7}&\textbf{82.6}\\
  Outdoor &132.4&27.8&61.8&0.0&20.6&\textbf{44.4}&\textbf{74.2}\\
  Avg.    &115.3&30.6&61.6&2.8&27.2&\textbf{55.6}&\textbf{78.4}\\
  \hline
  \end{tabular}
\end{wrapfigure}
To evaluate real-world performance, we design 12 long-range navigation tasks across indoor and outdoor environments and compare ViNT, EffoNAV, and GRONav. Trajectory lengths range from 60--200~m, and each task is repeated three times. Figure~\ref{fig:illustrate} shows a representative trajectory. Compared with simulation, real-world deployment introduces additional challenges, including illumination variation, uneven terrain, and obstacles including flower terraces and pedestrians.
Table~\ref{tab:navigation_real} shows that GRONav achieves an average SR of 55.6\%, substantially outperforming ViNT and EffoNAV. Notably, GRONav attains a considerably higher PR than SR, suggesting that the robot completes most of the prescribed route before failure. This indicates that failures are primarily ``last-mile" errors near the goal, rather than the early trajectory divergence frequently observed in ViNT and EffoNAV.




%% file: section/sec5_conclusion.tex
\section{Conclusion}
\label{sec:conclusion}
We propose GRONav, a topological framework for long-range LCVN that unifies the navigation stack under the grounding principle. By grounding action in retrieval, semantics in map construction, and geometry in control, GRONav provides an interpretable pipeline and consistently improves both target retrieval accuracy and overall navigation success over strong baselines.
Looking ahead, we aim to extend GRONav to scalable urban environments and diverse navigation agents, further demonstrating the generalizability of the tri-grounded design in real-world embodied systems.


%% file: section/appendix.tex
\section{Implementation Details}
\label{sec:impl}

\textbf{High-level Retrieval.}
For each sub-instruction $i$ in the multipart language instructions, we first select the 20 nodes as the candidate pool with the highest CLIP similarity to the description of the landmark $d_i$, compute the retrieval scores using Equation~\ref{eq:reward}, and retain the top 5 nodes as the beam $\mathcal{B}_{i}$ for the next phase. The dynamic programming then considers all transitions from any node in the previous beam $\mathcal{B}_{i-1}$ to each candidate node $v$ in the current phase using Equation~\ref{eq:dp}, selecting the best transition. The spatial-jump penalty coefficient is $\alpha = 0.1$.
Heading-change classification uses a yaw threshold of $15^\circ$: changes below this are labeled
\texttt{Move forward}, left turns above this threshold are labeled \texttt{Turn left}, and right turns
above this threshold are labeled \texttt{Turn right}. We use Qwen3-VL-4B-Instruct (non-thinking mode) for both instruction decomposition and the CLIP+Qwen3 baseline.

\textbf{Low-level Navigation.}
History length is $T = 5$ observations.
The DINOv2 encoder uses the ViT-B/14 variant; EfficientNet uses the B0 configuration.
Feature dimension is $D = 1024$ after linear projection.
Loss coefficients are $\lambda_1 = 0.01$ and $\lambda_2 = 0.1$.
Training uses AdamW with learning rate $10^{-4}$, batch size 256, for 30 epochs.

\textbf{Semantic-Aware Keyframe Selection.}
In SKS, SAM 2 is only used to partite the image into regions and use the pixel area of each mask. Semantic entropy measures how evenly the image splits into object-level regions. The criterion is label-free and independent of the instruction, since the map is built before any instruction is given. Each pixel is assigned to at most one mask, so masks do not overlap; pixels not covered by any mask form the background term in Eq~\ref{eq:select}.

The perceptual error weight $\beta = 0.7$ in Equation~\ref{eq:etotal} follows~\citet{jha2025adaptive}.
The adaptive threshold uses a sliding window of size $W = 30$ frames.
The deviation multiplier $\theta_t = 0.75$ and the semantic entropy threshold $\theta_s = 0.3$
are selected by grid search on a held-out map segment from Town01.
To prevent degenerate graphs, we enforce a minimum inter-keyframe interval of 2 frames and a
maximum interval of 10 frames; these constraints are applied after both selection criteria.
Sensitivity analysis over $\theta_s \in [0.1, 0.5]$ shows that retrieval accuracy varies by at
most 4\% across this range, confirming robustness to moderate threshold variation.

\section{Experiment Setting}
\subsection{Data Collection}
\label{B.1}
The training data of GRONav is collected from a remote-controlled car, whose egocentric view differs noticeably from both the CARLA vehicle camera and the onboard view of a quadruped robot. Validation in CARLA and in real-world scenarios therefore requires a short fine-tuning stage to ensure reliable long-range LCVN.

\begin{wrapfigure}{r}{0.3\linewidth}
    \centering
    \includegraphics[width=1\linewidth]{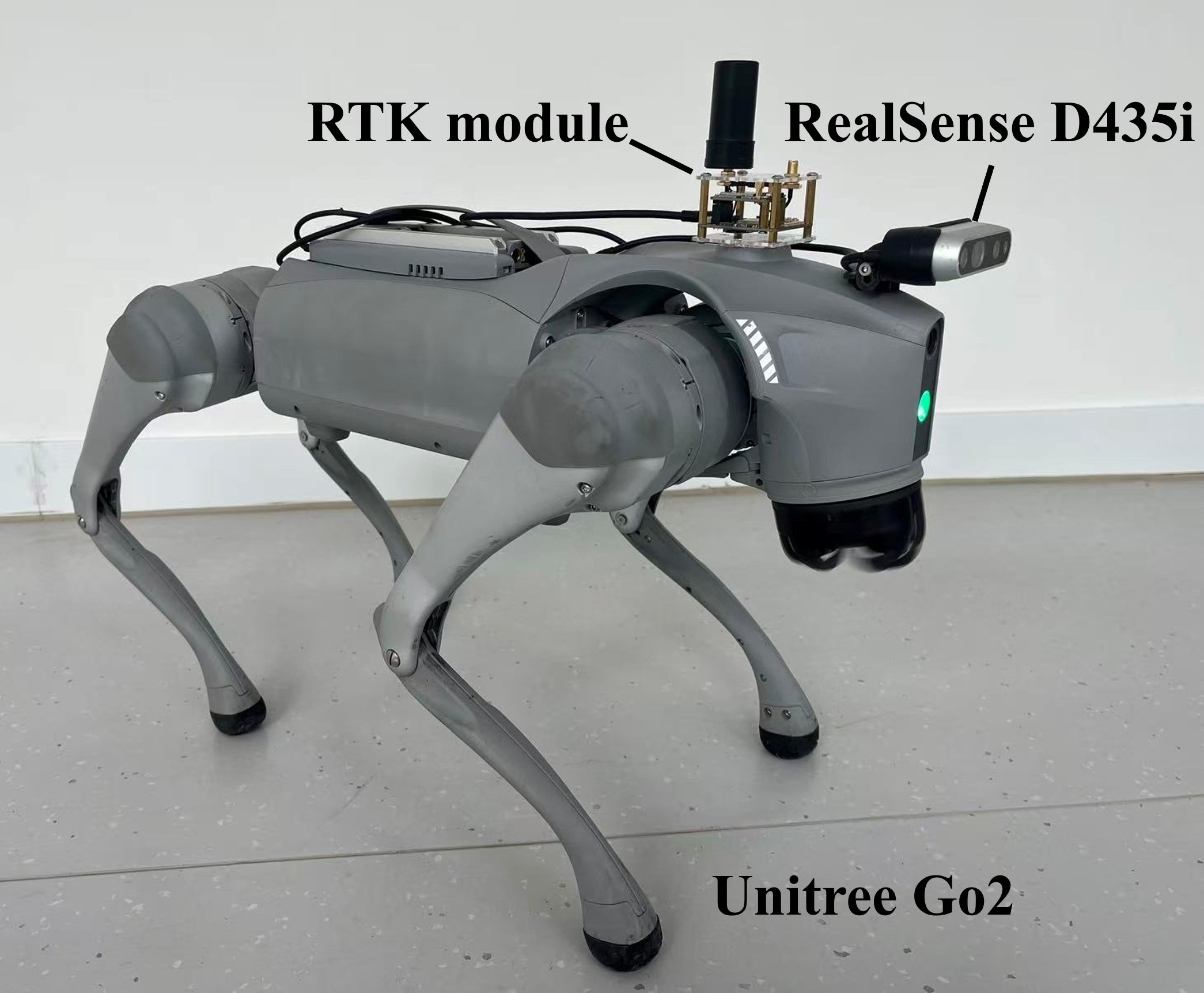}
    \caption{Quadruped robot setup used for real-world validation.}
    \label{appendix:robot}
\end{wrapfigure}
\begin{figure*}[htp]
  \centering
   \includegraphics[width=1\linewidth]{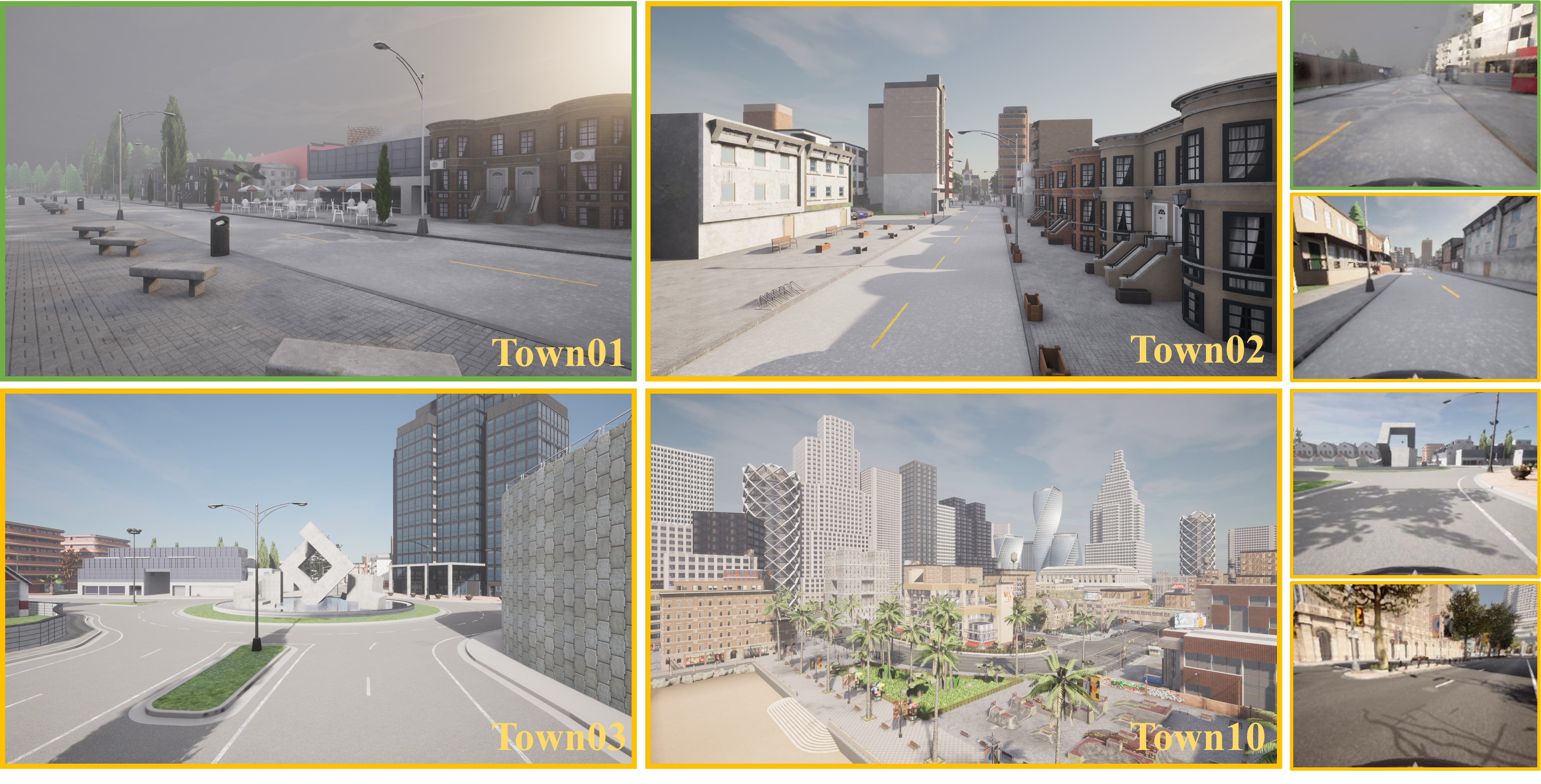}
   \caption{CARLA data used in our experiments. Fine-tuning data is collected in Town01, while evaluation is performed on Town02, Town03, and Town10, which differ in weather and scene composition.}
   \label{appendix:carla}
\end{figure*}
\begin{figure*}[htp]
  \centering
   \includegraphics[width=1\linewidth]{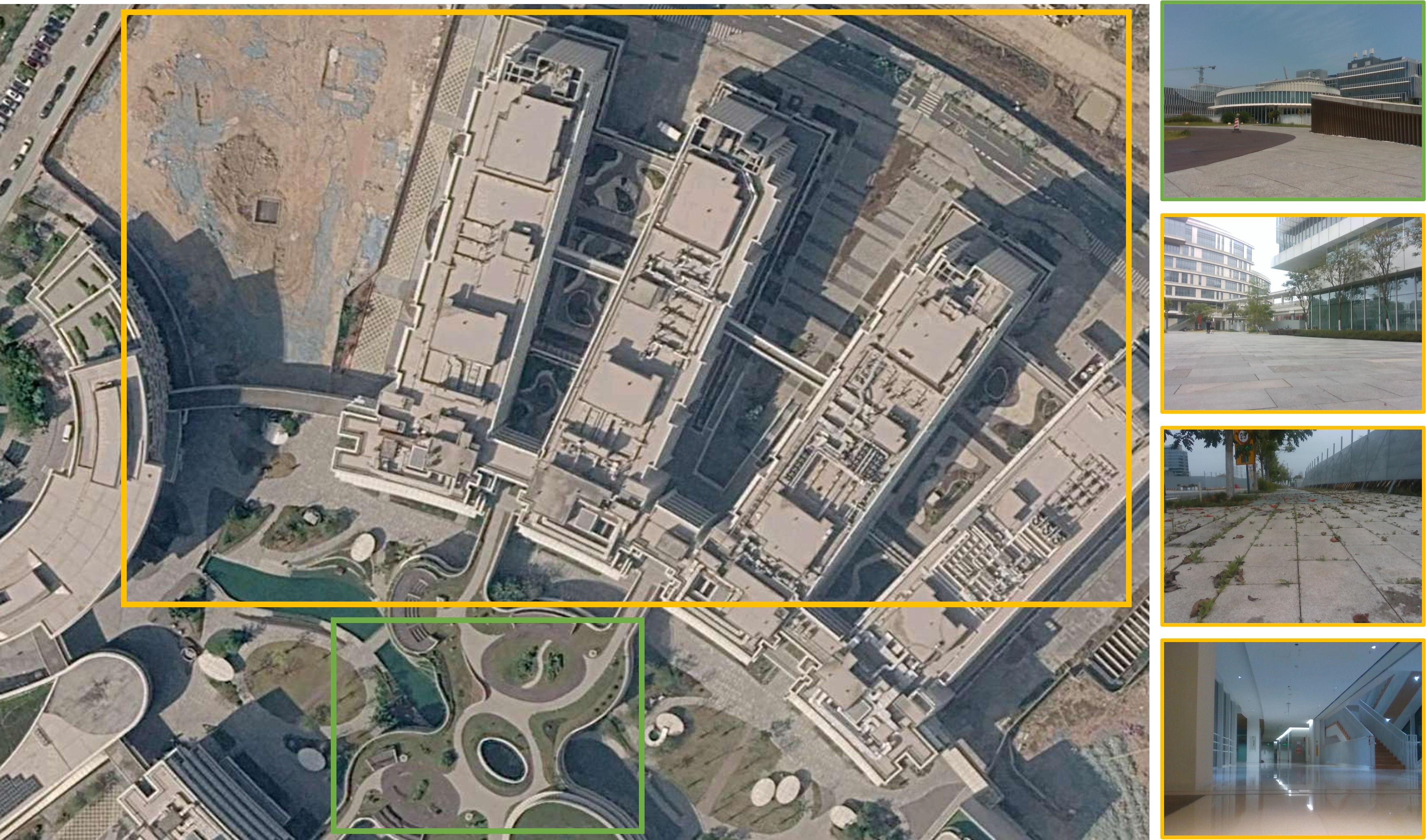}
   \caption{Real-world data collection. Green regions denote the area used for onboard fine-tuning; yellow regions denote the indoor and outdoor areas used for validation.}
   \label{appendix:real}
\end{figure*}

In the simulator, we collect roughly 30~min of driving data in Town01 for fine-tuning and evaluate on Town02, Town03, and Town10. As shown in Figure~\ref{appendix:carla}, the fine-tuning and evaluation scenes differ significantly in both weather conditions and object composition. For real-world validation, we collect an onboard dataset using a Unitree GO2 quadruped equipped with a RealSense D435i and an RTK module (Figure~\ref{appendix:robot}). Figure~\ref{appendix:real} highlights the area used for fine-tuning (green) and the area used for validation (yellow); the fine-tuning data contains only outdoor scenes, while validation tasks cover both outdoor and indoor scenes. The real-world fine-tuning set also lasts about 30~min.

We report \textbf{Success Rate (SR)}: the fraction of tasks where the agent reaches the goal and stop within a distance threshold (5~m in this paper); \textbf{Progress Rate (PR)}: the fraction of the prescribed trajectory completed before failure; \textbf{Retrieval Accuracy (Acc)}: the fraction of goal nodes correctly identified from the topological map; and \textbf{Compression Ratio (CR)}: the fraction of original map nodes pruned after keyframe selection.

\subsection{Task Lists}
\label{sec:tasks}
In this section we list all LCVN tasks used in our experiments: the retrieval task set (Table~\ref{tab:task_list1}), the CARLA navigation task set (Table~\ref{tab:task_list2}), and the real-world navigation task set (Table~\ref{tab:task_list3}). When selecting tasks, priority is given to landmarks that appear multiple times in the topological graph.

\begin{table}[htbp]
\small
\caption{Full task list for retrieval evaluation.}
\centering
\begin{tabular}{ccp{10.5cm}}
\toprule
\textbf{Task ID} & \textbf{Scene} & \textbf{Language Instruction}  \\
\midrule
1 &  \multirow{10}{*}{Town02} & Move forward to the gas station. \\
2 & & Move forward then turn left, go straight until you see a bus station. \\
3 & & Move forward to the traffic light. Then turn left, keep going until you see a bus station. \\
4 & & Move forward then turn left, guide me to the church. \\
5 & & Move forward then turn left, keep going until you see a red vending machine on your right side. \\
6 & & Take me to the entrance of the park. \\
7 & & Find the blue mailbox in the housing estate. \\
8 & & Guide me to the nearest traffic light. \\
\midrule
9  & \multirow{12}{*}{Town03} & Move forward then turn left, keep going then drive into the park with a left turn. \\
10 & & Move forward then turn right, go to the fountain in the building on your left hand side. \\
11 & & Drive me to the gas station. \\
12 & & Turn right and send me to the red housing estates. \\
13 & & Move forward then turn right, keep going until you see red blocks. \\
14 & & Drive to the building. Turn right, drive straight to the car park entrance. \\
15 & & Move forward then turn right, walk along the road until you see a bus station. \\
16 & & Move forward then turn left, keep going then drive into the park with a right turn. \\
\midrule
17 & \multirow{10}{*}{Town10} & Move forward and guide me to the park. \\
18 & & I want to go to the museum. \\
19 & & Walk along the road then turn left, take me to the hotel. \\
20 & & Move forward then turn left, you will find a car park entrance on your right side. \\
21 & & Move forward then turn left, keep going until you see a bus station. \\
22 & & Move forward then turn left at the museum, go to the park with sculpture. \\
23 & & Move forward then turn right, after that turn left and stop in front of the crossroad. \\
24 & & Take me to the nearest bus stop. \\
\bottomrule
\end{tabular}
\label{tab:task_list1}
\end{table}

\begin{table}[htbp]
\centering
\small
\caption{Navigation task list in CARLA simulator. Each task is characterized by its scene, trajectory length, and language instruction.}
\begin{tabular}{cccp{9cm}}
\toprule
\textbf{Task ID} & \textbf{Scene} & \textbf{Length (m)} & \textbf{Language Instruction} \\
\midrule
1 & \multirow{5}{*}{Town02} &  54 & Move forward to the gas station. \\
2 & & 147 & Take me to the church. \\
3 & &  95 & Move forward then turn left, go straight until you see a bus station. Keep moving then turn left, go straight until you see a bus station. \\
4 & &  47 & Find the blue mailbox in the housing estate. \\
\midrule
5 & \multirow{6}{*}{Town03} & 101 & Drive me to the park. \\
6 & & 107 & Move forward then turn right, go to the fountain in the building on your left hand side. Then drive me to the gas station. \\
7 & & 133 & Take me to the red stalls. \\
8 & & 105 & Move forward then turn left, you will see red stalls. Turn left then turn right, keep going to the car park entrance. \\
\midrule
9  & \multirow{5}{*}{Town10} & 111 & I want to go to the museum. \\
10 & & 141 & Guide me to the car park entrance. \\
11 & & 152 & Walk along the road then turn left, take me to the hotel. \\
12 & & 294 & Walk along the road then turn left to the sculpture. After that drive me to the park. \\
\bottomrule
\end{tabular}
\label{tab:task_list2}
\end{table}

\begin{table}[htbp]
\centering
\small
\caption{Navigation task list in real-world validation. Each task is characterized by its scene, trajectory length, and language instruction.}
\begin{tabular}{cccp{9cm}}
\toprule
\textbf{Task ID} & \textbf{Scene} & \textbf{Length (m)} & \textbf{Language Instruction} \\
\midrule
1 & \multirow{8}{*}{Indoor} &  126 & Move forward then turn right, keep going until you see a refrigerator on your left side. \\
2 & & 75 & Move forward then turn left, stop when you see a fire extinguisher.\\
3 & &  102 & Go straight ahead and turn left; you’ll see a printer. Keep going until you see the second vending-machine. \\
4 & &  63 & Move forward then turn left, stop when you see a plant. \\
5 & & 106 & Move forward then turn right, stop at the stairs. \\
6 & & 138 &Move forward then turn right, keep going until you see a plant. \\
\midrule
7 & \multirow{9}{*}{Outdoor} & 120 & move forward then turn right, stop when you see the traffic sign. \\
8 & & 197 & Guide me to the sculpture. Then turn left, keep going until you see an escalator. \\
9  & & 204 & Move forward to the sculpture, turn right then walk straight to the fire extinguisher.\\
10 & & 71 & Move forward to the  fire extinguisher. Keep going until you see another fire extinguisher. \\
11 & & 112 & Walk along the road to the bench. Keep going then turn left, turn left again, stop at the stair. \\
12 & & 91 & Move forward the traffic sign, then guide me to stairs. \\
\bottomrule
\end{tabular}
\label{tab:task_list3}
\end{table}

\section{Additional Experimental Results}
\label{sec:more_results}

\subsection{Ablation on action-grounded retrieval}

Table~\ref{tab:ablation_retrieval} shows retrieval accuracy under different combinations. The table shows that, Dynamic Programming (DP) enhance retrieval accuracy by selecting nodes that are reachable and spatially nearby. While action grounding is still essential, it leverages directional cues from the instruction to disambiguate semantically similar landmarks, which DP alone cannot guarantee—matching the retrieved node to the location described in the instructions. However, action grounding in isolation may converge to locally optimal solutions for individual sub-instructions, losing sight of the global instruction goal. GRONav unifies the two by combining semantic matching, spatial consistency, and action grounding, thereby balancing local disambiguation with global coherence and achieving the best performance.

\begin{table}[h]
\centering
\caption{Ablation study on action-grounded retrieval.}
\begin{tabular}{lcccc}
\hline
\textbf{Method} & \textbf{Town02} & \textbf{Town03} & \textbf{Town10} & \textbf{Avg.} \\
\hline
CLIP only & 50.0 & 37.5 & 37.5 & 41.7 \\
CLIP+DP\&Regulation & 66.7 & 58.3 & 50.0 & 58.3 \\
CLIP+action grounding & 91.7 & 83.3 & 79.2 & 84.7 \\
GRONav & 100.0 & 87.5 & 87.5 & 91.7 \\
\hline
\end{tabular}

\label{tab:ablation_retrieval}
\end{table}

\subsection{Ablation on semantic-grounded keyframe selection}

Semantic-Grounded Keyframe Selection (SKS) jointly considers both visual-change criterion and semantic entropy. The visual-change-based methods (AKS~\cite{jha2025adaptive} and ORB~\cite{mur2015orb,mur2017orb}) represent the case where only the visual criterion is retained. We further supplemented our ablation experiments with the SKS without semantic groudning (Table~\ref{tab:ablation_sks}), and its retrieval success rate compared to other baselines at the same compression ratio is shown in the table below. In terms of average Acc, SKS without semantics shows a significant drop in retrieval performance, indicating that semantics are crucial for task retrieval.

\begin{table}[h]
\centering
\caption{Ablation study on semantic-grounded keyframe selection.}
\begin{tabular}{lccccc}
\hline
\textbf{Scene} & \textbf{AKS} & \textbf{ORB} & \textbf{Uniform} & \textbf{SKS (w/o semantic)} & \textbf{SKS} \\
\hline
Town02 & 62.5 & 62.5 & 87.5 & 62.5 & 87.5 \\
Town03 & 75.0 & 50.0 & 62.5 & 70.8 & 87.5 \\
Town10 & 87.5 & 75.0 & 75.0 & 87.5 & 75.0 \\
Avg. & 75.0 & 62.5 & 75.0 & 73.6 & 83.3 \\
\hline
\end{tabular}
\label{tab:ablation_sks}
\end{table}

\subsection{Ablation on the depth-alignment coefficient}
\label{sec:lambda}
In Equation~\ref{eq:loss}, the two hyper-parameters $\lambda_1$ and $\lambda_2$ balance the waypoint loss and the depth-alignment loss against the distance loss. We follow prior work~\citep{shah2023vint,sridhar2023nomad,wang2025dynanav,shen2025effonav} and fix $\lambda_1 = 0.01$; the sensitivity of $\lambda_2$, which controls the strength of spatial grounding, is reported in Table~\ref{tab:lambda}. Moderate values of $\lambda_2 \in [0.05, 0.5]$ yield comparable performance (within 10 SR points of the optimum), indicating that GRONav is robust to the choice of depth-alignment strength. When $\lambda_2$ is too small ($\lambda_2{=}0.01$) the depth signal is too weak to anchor visual tokens and SR drops to 69.4\%; when $\lambda_2$ is too large ($\lambda_2{=}1$) the depth loss dominates the main distance and waypoint objectives, degrading SR to 61.7\%. The best result is obtained at $\lambda_2{=}0.1$, which we adopt as the default.

\begin{table}[t]
  \centering
  \setlength{\tabcolsep}{4pt}
  \renewcommand{\arraystretch}{1.15}
  \caption{Navigation performance (\%) under different values of the depth-alignment coefficient $\lambda_2$. SR is reported over 60 trials (4 tasks $\times$ 15 runs) per scene; $\lambda_1$ is fixed at 0.01.}
  \label{tab:lambda}
  \begin{tabular}{l c *{5}{cc}}
  \hline
  \textbf{Method} & Avg.
  & \multicolumn{2}{c}{$\lambda_2=0.01$}
  & \multicolumn{2}{c}{$\lambda_2=0.05$}
  & \multicolumn{2}{c}{$\lambda_2=0.1$}
  & \multicolumn{2}{c}{$\lambda_2=0.5$}
  & \multicolumn{2}{c}{$\lambda_2=1$}\\
  \cmidrule(lr){3-4}\cmidrule(lr){5-6}\cmidrule(lr){7-8}\cmidrule(lr){9-10}\cmidrule(lr){11-12}
  \textbf{Metric} & len (m) & SR & PR & SR & PR & SR & PR & SR & PR & SR & PR\\
  \hline
  Town02 & 94.6  & 95.0 & 97.2 & 100.0& 100.0& 100.0 & 100.0 & 91.7 & 96.0 & 80.0 & 90.5 \\
  Town03 & 111.3 & 71.7 & 86.3 & 73.3 & 90.1 & 78.3  & 93.7  & 70.0 & 87.5 & 46.7 & 74.2 \\
  Town10 & 174.4 & 81.7 & 88.5 & 85.0 & 91.4 & 90.0  & 94.8  & 78.3 & 89.2 & 76.7 & 83.2 \\
  Avg.   & 126.8 & 82.8 & 90.7 & 86.1 & 93.8 & 89.4  & 96.2  & 80.0 & 90.9 & 68.1 & 82.6 \\
  \hline
  \end{tabular}
\end{table}
  


In the main experiments and visualizations, we evaluate GRONav using DepthAnything2~\cite{depth_anything_v2} and DINOv2~\cite{oquab2023dinov2} to ensure a fair comparison, as baselines such as EffoNav also adopt the same encoder. Here, we additionally provide results for GRONav trained with DepthAnything3~\cite{depthanything3} and DINOv3~\cite{simeoni2025dinov3}, as shown in Table~\ref{full}. The original model in the main text is renamed GRONav-v2, while the newer one is denoted GRONav-v3. The experimental setting is identical to that in Table~\ref{tab:navigation_dense}. As shown in the table, after replacing the encoder block, the average performance improves from 89.4\% to 93.9\%, demonstrating that GRONav adapts well to different encoders and that employing a stronger encoder indeed enhances model performance.

\begin{table}[ht]
  \centering
  \caption{Navigation performance (\%) of GRONav-v2 and GRONav-v3 across CARLA scenes.}
  \label{tab:gronav_comparison}
  \begin{tabular}{lcccccccc}
    \toprule
    \multirow{2}{*}{Method} & \multicolumn{2}{c}{Town02} & \multicolumn{2}{c}{Town03} & \multicolumn{2}{c}{Town10} & \multicolumn{2}{c}{Avg.} \\
    \cmidrule(lr){2-3} \cmidrule(lr){4-5} \cmidrule(lr){6-7} \cmidrule(lr){8-9}
     & SR & PR & SR & PR & SR & PR & SR & PR \\
    \midrule
    GRONav-v2 & 100.0 & 100.0 & 78.3 & 93.7 & 90.0 & 94.8 & 89.4 & 96.2 \\
    GRONav-v3 & 100.0 & 100.0 & 88.3 & 96.1 & 93.3 & 98.9 & 93.9 &98.3 \\
    \bottomrule
  \end{tabular}
  \label{full}
\end{table}

\subsection{Supplementary results}

Table~\ref{tab:navigate_sparse_full} provides the full version of Table~\ref{tab:navigate_sparse} in the main paper, reporting both success rate (SR) and progress rate (PR) for every keyframe selection method and navigation model.

\begin{table*}[ht]
\centering
\small
\caption{Navigation performance (SR and PR, \%) on maps compressed by different keyframe selection methods, evaluated across three navigation models. \textbf{Bold} and \textit{italic} denote the best and second-best results per navigation model.}
\begin{tabular}{l *{12}{c}}
\toprule
\multirow{2}{*}{\textbf{Method}} & \multicolumn{6}{c}{\textbf{AKS}} & \multicolumn{6}{c}{\textbf{ORB}} \\
\cmidrule(lr){2-7} \cmidrule(lr){8-13}
 & \multicolumn{2}{c}{ViNT} & \multicolumn{2}{c}{EffoNAV} & \multicolumn{2}{c}{GRONav}
 & \multicolumn{2}{c}{ViNT} & \multicolumn{2}{c}{EffoNAV} & \multicolumn{2}{c}{GRONav} \\
\cmidrule(lr){2-3} \cmidrule(lr){4-5} \cmidrule(lr){6-7}
\cmidrule(lr){8-9} \cmidrule(lr){10-11} \cmidrule(lr){12-13}
\textbf{Metric} & SR & PR & SR & PR & SR & PR & SR & PR & SR & PR & SR & PR \\
\midrule
Town02 & 91.7 & 98.8 & 50.0 & 83.6 & 75.0 & 91.9 & 95.0 & 98.1 & 83.3 & 95.5 & 75.0 & 90.4 \\
Town03 & 65.0 & 88.0 & 46.7 & 75.2 & 73.3 & 92.3 & 68.3 & 83.2 & 33.3 & 75.8 & 77.7 & 92.7 \\
Town10 & 21.7 & 54.3 & 16.7 & 55.6 & 53.3 & 86.4 & 20.0 & 55.8 & 50.0 & 75.9 & 53.3 & 87.7 \\
Avg.   & 59.5 & \textit{80.4} & 37.8 & 71.5 & 67.2 & 90.2 &\textbf{61.1}& 79.0 &\textit{55.5} & \textbf{82.4} &\textit{ 68.7} &\textit{ 90.3} \\
\midrule
 \multirow{2}{*}{Method} & \multicolumn{6}{c}{\textbf{Uniform}}  & \multicolumn{6}{c}{\textbf{SKS (ours)}}\\
\cmidrule(lr){2-7} \cmidrule(lr){8-13}
 & \multicolumn{2}{c}{ViNT} & \multicolumn{2}{c}{EffoNAV} & \multicolumn{2}{c}{GRONav}
& \multicolumn{2}{c}{ViNT}  & \multicolumn{2}{c}{EffoNAV} & \multicolumn{2}{c}{GRONav}\\
\cmidrule(lr){2-3} \cmidrule(lr){4-5} \cmidrule(lr){6-7}
\cmidrule(lr){8-9} \cmidrule(lr){10-11} \cmidrule(lr){12-13}
\textbf{Scene} & SR & PR & SR & PR & SR & PR & SR & PR & SR & PR & SR & PR \\
\midrule
Town02 & 93.3 & 99.3 & 76.7 & 86.2 & 55.0 & 80.0 & 95.0 & 99.1 & 83.3 & 95.9 & 85.0 & 97.4 \\
Town03 & 60.0 & 79.3 & 40.0 & 77.9 & 73.3 & 93.0 & 58.3 & 92.7 & 50.0 & 84.0 & 81.7 & 91.9 \\
Town10 & 25.0 & 56.0 & 33.3 & 70.7 & 48.3 & 79.9 & 28.3 & 59.0 & 36.7 & 61.5 & 73.3 & 90.4 \\
Avg.   & 59.4 & 78.2 & 50.0 & 78.3 & 58.9 & 84.3 & \textit{60.5} & \textbf{83.6} & \textbf{56.7} & \textit{80.5} & \textbf{80.0} & \textbf{93.2} \\
\bottomrule
\end{tabular}
\label{tab:navigate_sparse_full}
\end{table*}

Following~\cite{wang2025dynanav}, we additionally report offline evaluation metrics on the four training datasets in Table~\ref{tab:appendix_metrics} for reference, restricting the comparison to transformer-based methods. $\mathrm{Sim}(a_t, a_t^{gt})$ and $\mathrm{Sim}(w_t, w_t^{gt})$ measure the similarity between the predicted action/waypoints and the ground truth ($\uparrow$); $\mathcal{L}_{\text{action}}$ and $\mathcal{L}_{\text{dist}}$ report the corresponding losses ($\downarrow$).

\begin{table}[htbp]
\centering
\caption{Offline quantitative comparison on four training datasets: RECON, Stanford, SACSoN, and SCAND. Higher $\mathrm{Sim}$ and lower losses are better.}
\label{tab:appendix_metrics}

\resizebox{\linewidth}{!}{
\begin{tabular}{llcccc|llcccc}
\toprule
\textbf{Dataset} & \textbf{Method} & $\mathrm{Sim}(a_t,a_t^{gt})$ & $\mathrm{Sim}(w_t,w_t^{gt})$ & $\mathcal{L}_{\text{action}}$ & $\mathcal{L}_{\text{dist}}$ &
\textbf{Dataset} & \textbf{Method} & $\mathrm{Sim}(a_t,a_t^{gt})$ & $\mathrm{Sim}(w_t,w_t^{gt})$ & $\mathcal{L}_{\text{action}}$ & $\mathcal{L}_{\text{dist}}$ \\
\midrule

\multirow{4}{*}{RECON}
& ViNT      & 94.49 & 96.20 & 0.285 & 6.94  &
\multirow{4}{*}{SACSoN}
& ViNT      & 89.66 & 93.16 & 0.686 & 10.95 \\
& DynaNav   & 94.92 & 96.53 & 0.191 & \textbf{6.26} &
& DynaNav   & 90.54 & 93.72 & 0.493 & 9.62 \\
& EffoNAV   & 95.87 & 97.02 & \textbf{0.120} & 6.40  &
& EffoNAV   & 92.28 & 93.36 & \textbf{0.285} & \textbf{8.25} \\
& \textbf{GRONav}
          & \textbf{95.89} & \textbf{97.09} & 0.123 & 6.30  &
& \textbf{GRONav}
          & \textbf{93.36} & \textbf{95.22} & 0.270 & 8.47 \\
\midrule

\multirow{4}{*}{Stanford}
& ViNT      & 88.50 & 93.47 & 0.530 & 15.80 &
\multirow{4}{*}{SCAND}
& ViNT      & 95.43 & 96.89 & 0.140 & 16.08 \\
& DynaNav   & 89.07 & 93.66 & 0.450 & 14.23 &
& DynaNav   & 96.85 & 97.03 & 0.130 & 14.41 \\
& EffoNAV   & 89.23 & 94.93 & 0.320 & 12.30 &
& EffoNAV   & 97.29 & 97.31 & \textbf{0.100} & \textbf{11.45} \\
& \textbf{GRONav}
          & \textbf{91.26} & \textbf{95.77} & \textbf{0.290} & \textbf{11.89} &
& \textbf{GRONav}
          & \textbf{97.46} & \textbf{97.37} & 0.110 & 11.64 \\
\bottomrule
\end{tabular}
}\vspace{-8pt}
\end{table}

\begin{figure}[ht]
  \centering
   \includegraphics[width=1\linewidth]{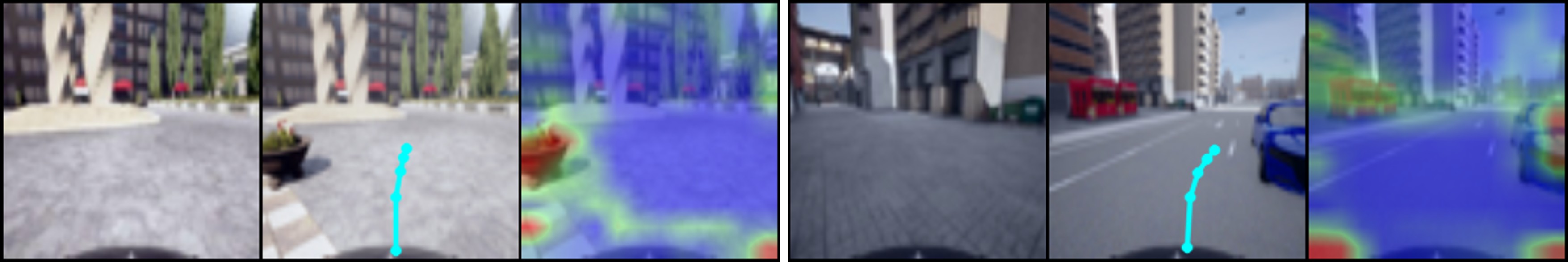}
   \caption{Additional attention-heatmap visualizations. Each row shows the target observation, the predicted waypoint trajectory, and the attention heatmap.}
   \label{appendix4}
\end{figure}

For qualitative analysis, we provide additional attention heatmaps in Figure~\ref{appendix4}, showing that the policy consistently concentrates on obstacles and path boundaries when predicting waypoints.

\begin{figure}[ht]
  \centering
   \includegraphics[width=0.8\linewidth]{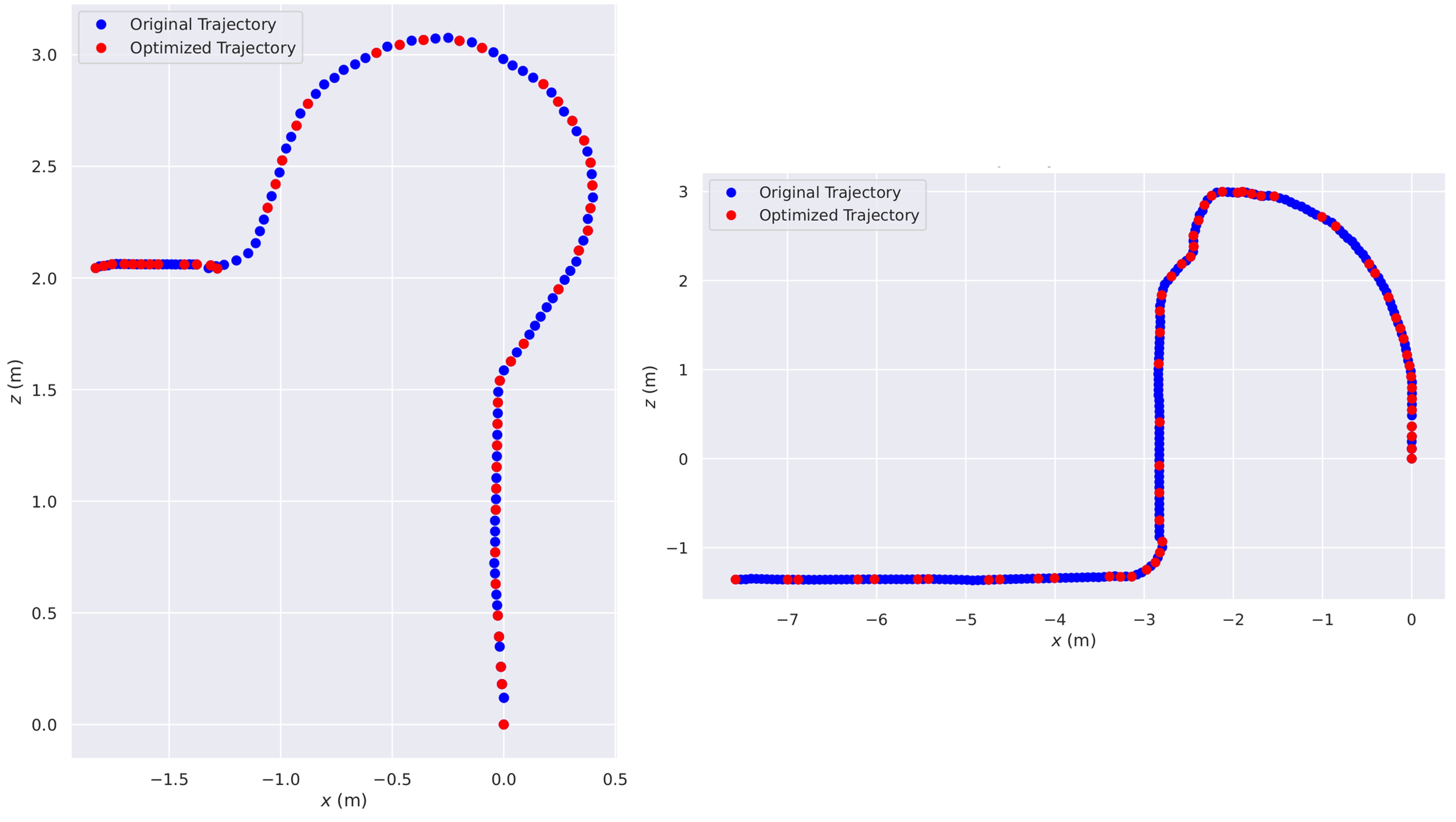}
   \caption{Visualization of SKS. Blue nodes denote the trajectory under the dense map; red nodes denote the trajectory under the compressed map.}
   \label{appendix5}
   \vspace{-5pt}
\end{figure}

Figure~\ref{appendix5} visualizes the effect of SKS: blue nodes mark the trajectory under the dense map, and red nodes mark the trajectory under the compressed map. The compressed trajectory is dense at turns and sparse on straight sections, consistent with a compression scheme driven by visual change. Because SKS also uses semantic information, retained nodes remain dense in semantically rich regions even when the visual change is modest.

\section{Relation to Standard VLN Benchmarks}
\label{app:scope}
Standard vision-language navigation (VLN) benchmarks on vision language navigation and the methods built on them are often suggested as evaluation targets for language-conditioned navigation. We do not adopt them, because the quantities they measure are defined by a map representation and an action space that our task does not have. Table~\ref{tab:scope} lists the differences that block a direct comparison.

\begin{table*}[ht]
\centering
\small
\setlength{\tabcolsep}{5pt}
\caption{Why standard VLN benchmarks do not transfer to our setting.}
\label{tab:scope}
\begin{tabular}{p{1.2cm}p{5.4cm}p{5.5cm}}
\toprule
 & VLN tasks (R2R-CE, RxR-CE, etc.)  & Our work \\
\midrule
Map & Prebuilt on indoor Matterport scans and given to the agent; nodes are panoramic viewpoints on a dense, fixed graph & Built online from a robot trajectory and then compressed; each node stores one ego-centric frame \\
\midrule
Action & Discrete viewpoint selection, or short continuous steps inside the same scanned scene & A continuous low-level policy executed over tens to hundreds of meters, indoors and outdoors \\
\midrule
Instruction & Fine-grained, step-by-step directions tied to successive viewpoints & One long instruction grounded onto a sparse sequence of visually similar landmarks \\
\midrule
Success & Reaching a designated viewpoint, or a nearby pose, on the given graph & Landmark disambiguation after compression, plus collision-free execution of the retrieved subgoals \\
\bottomrule
\end{tabular}
\vspace{-5pt}
\end{table*}

Continuous variants do not remove the mismatch. R2R-CE~\citep{krantz2020beyond} replaces viewpoint teleportation with continuous control, and LHPR-VLN~\citep{song2025towards} extends the horizon, but both still navigate a prebuilt indoor scan whose graph, scenes, and episodes are given in advance. Planners such as ETPNav~\citep{an2024etpnav} and MapGPT~\citep{chen2024mapgpt} are likewise tied to that graph. Our failure modes are different: retrieval among visually similar landmarks after aggressive compression, and collision-free control from a single forward-facing camera. Their episode splits, navigation graphs, and metrics therefore cannot be reused, and we instead follow the protocol of topological visual navigation~\citep{shah2023vint,shah2023lm}.

\section{Limitations}
Most real-world failures occur in the ``last-mile'' phase near the goal, indicating limited fine-grained obstacle avoidance in cluttered environments; integrating a local reactive planner may alleviate this issue. In addition, GRONav assumes a pre-built topological graph and does not support dynamic map updates (e.g., new obstacles or structural changes). Extending the framework to incremental graph and semantic updates remains an open problem.
 Our real-world experiments reveal that most failures occur in the ``last-mile'' phase near the goal, suggesting that the current policy lacks fine-grained obstacle avoidance capability in cluttered spaces---integrating local planners or reactive controllers could address this.  Finally, the current framework assumes a pre-collected topological graph and does not handle dynamic map updates (e.g., new construction or blocked paths); extending GRONav to incrementally update both the graph structure and its semantic annotations remains an open challenge.
